\pdfoutput=1
\PassOptionsToPackage{table,dvipsnames}{xcolor}
\PassOptionsToPackage{hyphens}{url}
\documentclass[]{fairmeta}

\usepackage{amsmath}
\usepackage{amssymb}
\usepackage{xspace}
\usepackage{enumitem}
\usepackage{wrapfig}

\usepackage{tabularx}

\makeatletter
\DeclareRobustCommand\onedot{\futurelet\@let@token\@onedot}
\def\@onedot{\ifx\@let@token.\else.\null\fi\xspace}
\def\eg{\emph{e.g}\onedot}
\def\ie{\emph{i.e}\onedot}
\makeatother

\newcommand{\ours}{Code2Pref\xspace}
\definecolor{lightlightblue}{RGB}{235,245,255}

\usepackage{listings}
\lstdefinestyle{prompt}{
  basicstyle=\scriptsize\ttfamily,
  lineskip=-0.4pt,
  breaklines=true, breakatwhitespace=false, breakindent=0pt,
  columns=fullflexible, keepspaces=true,
  frame=none, aboveskip=0pt, belowskip=0pt, xleftmargin=0pt,
  showstringspaces=false, extendedchars=true, upquote=true,
  literate={—}{{\textemdash}}1,
}
\newcommand{\promptbox}[3]{%
  \begin{table}[!htp]
  \centering
  \caption{#2}
  \label{#3}
  \vspace{-1mm}
  \begin{tcolorbox}[width=\textwidth,
                    boxsep=1pt, left=3pt, right=3pt, top=2pt, bottom=2pt]
  \lstinputlisting{#1}
  \end{tcolorbox}
  \end{table}%
}


\makeatletter
\newcommand{\needspace}[1]{\par\penalty-100\begingroup
  \setlength{\dimen@}{#1}\dimen@ii\pagegoal \advance\dimen@ii-\pagetotal
  \ifdim\dimen@>\dimen@ii \ifdim\dimen@ii>\z@ \vfil\fi \break\fi\endgroup}
\makeatother

\newcommand{\wrapwidth}{0.53\textwidth}
\newcommand{\fitwidth}[2][1.0]{%
  \resizebox{\ifdim\width>#1\linewidth #1\linewidth\else\width\fi}{!}{#2}%
}
\DeclareFontShape{T1}{optimistic}{m}{n}{<-> s * [0.88] assets/optimistic}{\fontdimen4\font=0.3\fontdimen4\font}
\DeclareFontShape{T1}{optimistic}{b}{n}{<-> s * [0.88] assets/optimistic}{\fontdimen4\font=0.3\fontdimen4\font}

\setcitestyle{numbers,square,comma}
\makeatletter\def\NAT@sort{1}\def\NAT@cmprs{1}\makeatother
\title{Code2Pref: Visual Code as an Interface for Constructing Multimodal Preference}

\author[1,2,\dagger]{Tianyi~Xiong}
\author[2]{Chenxi~Liu}
\author[3]{Chunyuan~Deng}
\author[4]{Jinfa~Huang}
\author[1]{Kaiyu~Zhang}
\author[1]{Xiaofang~Wang}
\author[2]{Ramani~Duraiswami}
\author[1]{Xiaoyu~Sun}
\author[1]{Shuyan~Dong}

\affiliation[1]{Meta~Superintelligence~Labs}
\affiliation[2]{University~of~Maryland, College~Park}
\affiliation[3]{Rice~University}
\affiliation[4]{University~of~Rochester}

\contribution[\dagger]{Work done during internship at Meta}

\abstract{%
Reward models are essential for evaluating and aligning visual generative models, and their reliability is largely determined by the preference data used to train them.
Human preference datasets are costly to collect and typically rely on post-hoc comparisons of sampled images, which
provide limited supervision on specific failure modes.
Meanwhile, recent methods that extract rubrics or synthesize negatives through natural language offer no direct check in the visual space.
To address these limitations, we introduce \ours, which uses \textbf{visual code} as an interface for constructing multimodal preference data.
Building on SVG programs that render directly into images while exposing visual attributes as editable structure, \ours
derives executable constraints from a prompt, generates preference pairs through controlled edits of a program or
constraint-based ranking of independent samples, and screens the pairs through code and visual checks.
The code-level differences further supervise the reward model's reasoning during training.
Experiments show that code-constructed preferences transfer to general visual domains:
(1) as an evaluator, \ours improves the overall accuracy of two VLM backbones across five preference benchmarks, outperforming counterparts trained on human preference data and matching or surpassing leading open-source generative reward models; and
(2) as an RL reward, it consistently improves a diffusion model in text-to-image generation.
}

\metadata[Homepage]{\url{https://tyxiong23.github.io/code2pref}}

\hypersetup{
  pdftitle={Code2Pref: Visual Code as an Interface for Constructing Multimodal Preference},
  pdfauthor={Tianyi Xiong, Chenxi Liu, Chunyuan Deng, Jinfa Huang, Kaiyu Zhang, Xiaofang Wang, Ramani Duraiswami, Xiaoyu Sun, Shuyan Dong},
}

\begin{document}

\maketitle

\section{Introduction}
\label{sec:intro}

Reliable reward models provide scalable feedback for benchmarking and improving multimodal
foundation models~\cite{bai2025qwen3,comanici2025gemini,hurst2024gpt,li2024llava,hong2025glm,wang2025internvl3,pu2025judge,jin2026omni,liu2026grounding}, supporting reinforcement post-training and test-time scaling~\cite{zheng2026diffusionnft,liu2026flow,black2024training,jiang2026t2i}.
For visual generation, given a text prompt and candidate images, a reward model must assess
both perceptual quality and adherence to the user's intent~\cite{xu2023imagereward,kirstain2023pick,wu2023human,ma2025hpsv3,zhang2024learning}.
Its effectiveness therefore depends critically on the training data: preference examples must
capture diverse visual differences and provide reliable supervision for distinguishing them.

Existing image preference data is predominantly collected via human annotation~\cite{kirstain2023pick,ma2025hpsv3,wu2023human}, where
annotators choose the better of two images generated from the same
prompt.
This paradigm captures genuine human judgments and has enabled strong reward models,
but it is costly to scale.
Moreover, the comparisons are limited to whatever differences happen to arise between
sampled candidates, making it hard to obtain structured, fine-grained supervision on
specific failure modes or prompt violations.
Recent work addresses these limitations from two directions: 1) Preference extraction methods use VLMs to derive sample-level criteria from human
preferences or model knowledge, and then consolidate them into structured
rubrics~\cite{tian2026auto,kao2026autorubric}.
However, assessing the corresponding visual differences depends on the VLM's own capabilities, without a direct visual check.
2) Other approaches synthesize preference supervision, either by generating negative prompts and images
via in-context learning~\cite{patel2024tripletclip} or spatial perturbation~\cite{tang2026enhancing},
or by obtaining automated preferences through multi-MLLM consensus~\cite{lai2026posterreward}.
However, image generators may not faithfully realize the differences specified in text, and consensus labels
inherit the blind spots shared by the judge models.

\begin{wrapfigure}{R}{\wrapwidth}
  \centering
  \vspace{-2mm}
  \includegraphics[width=\linewidth]{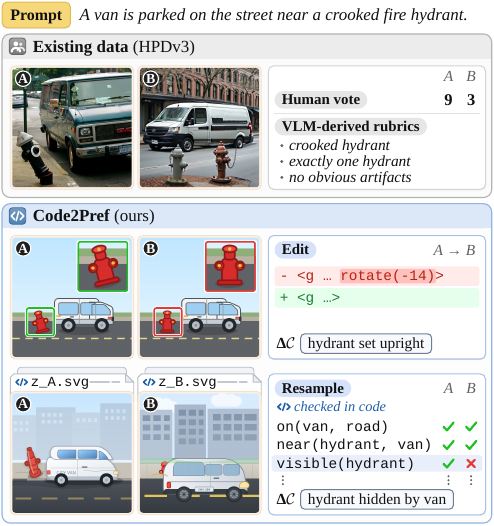}
  \caption{
  \textbf{Constructing multimodal preferences.}
  Existing methods largely rely on human votes or
VLM-derived rubrics. \ours instead builds pairs from visual code, either by a controlled edit
that introduces a targeted violation or by independent resampling ranked by
code-level checks.
  }
  \vspace{-3mm}
  \label{fig:teaser}
\end{wrapfigure}

This gap motivates an interface that connects high-level preference specifications with
explicitly constructed and checkable differences in visual content.
We propose \textbf{visual code as such an interface} (\Cref{fig:teaser}).
Visual programs such as SVG render directly into images while exposing objects, attributes,
text, and layout as editable program structure.
A targeted difference in these properties can be implemented by constructing or modifying
the code, and checked with executable predicates.
Visual code thus provides a shared interface for specifying, constructing, and checking the
distinctions that each preference pair in the training data is meant to capture.
This raises a crucial research question: \emph{can preferences constructed through visual code
  provide supervision that generalizes beyond code-rendered images to reward modeling for general visual generation?}

We introduce \ours, which integrates visual code as an interface for preference data
construction and reward model training.
Preference pairs are built from SVG programs through a
\textsc{Plan}--\textsc{Generate}--\textsc{Verify} pipeline.
Given a prompt, \textsc{Plan} derives executable constraints over code-representable
properties and selects targets for editing.
\textsc{Generate} either edits a program locally to violate the targets (\textsc{Edit}), which determines the preference by
construction, or samples multiple programs (\textsc{Resample}).
\textsc{Verify} screens each pair with code- and visual-level checks and forms resampled pairs
by the number of constraint violations.
Each pair keeps its code-level difference as construction metadata.
Edited pairs are optionally converted to a natural-image appearance by a symmetric image edit designed to preserve their code-level difference.
During training, the reward model observes only the prompt and the image pair, while the construction metadata defines an auxiliary reward on whether its reasoning identifies the recorded difference, tying its verdict to the code-level evidence.

Experimental results show that:
1) As a pairwise evaluator, \ours improves the overall accuracy of Qwen3-VL-8B-Instruct and Qwen3.5-9B across multimodal
preference benchmarks, outperforming their HPDv3-trained counterparts and matching or
surpassing the leading open-source UnifiedReward checkpoints~\citep{wang2025unified}; and
2) As a reward for downstream RL, \ours improves SD3.5-Medium on all four text-to-image benchmarks.
\ours further enables self-evolving reward training: with self-constructed pairs, Qwen3.5-9B improves its judgment
accuracy by $+3.4$ (\textsc{Edit}) and $+3.2$ (\textsc{Resample}).
A property-level analysis shows that \ours improves the untuned VLMs on all seven code-representable properties
and remains robust on the other preference dimensions, whereas the HPDv3-trained counterparts gain primarily on
aesthetics.

Our contributions are summarized as follows:
\begin{itemize}[leftmargin=1.4em,itemsep=1pt,topsep=0pt]

    \item We propose visual code as an interface for constructing multimodal preference data, where each pair is tied to explicit code-level differences that are constructed in programs and screened by execution.

    \item We introduce \ours, a code-instructed \textsc{Plan}--\textsc{Generate}--\textsc{Verify} pipeline for constructing multimodal preference data, which supports targeted error construction, programmatic screening, and symmetric naturalization toward natural images.

    \item \ours yields generative reward models that transfer to general visual domains, comparing favorably with those
    trained on human preferences and providing effective rewards for text-to-image RL, and further enables self-evolving reward training.

\end{itemize}

\section{Related Work}
\label{section:related}

\textbf{Multimodal Generative Reward.}
Model-based evaluators are widely used for scalable multimodal
evaluation~\cite{zhang2023gpt,xiong2025llava,sun2026drivejudge,lee2024prometheus} and preference alignment~\cite{zhang2026basereward,wang2025llava,xiong2026phycritic,lee2023aligning}. For text-to-image generation, ImageReward, PickScore and HPSv3 learn scalar rewards from large-scale human preference annotation~\cite{xu2023imagereward,kirstain2023pick,ma2025hpsv3}; VisionReward models fine-grained preferences across quality dimensions~\cite{xu2026visionreward}; RewardDance studies reward scaling~\cite{wu2025rewarddance};
and UnifiedReward uses a single VLM-as-a-Judge~\cite{pu2025judge} for both understanding and
generation~\cite{wang2025unified,wang2026unified}.
In parallel, preference benchmarks evaluate reward models against holistic pairwise human votes or per-dimension judgments~\cite{li2025vl,yasunaga2025multimodal,hu2026multimodal,jiang2024genai,li2024genai,xiong2026multi}.
Our work advances multimodal reward from the data perspective, using visual code as an interface to construct preference pairs with explicit, checkable visual differences.

\begin{figure*}[t]
  \centering
  \includegraphics[width=\textwidth]{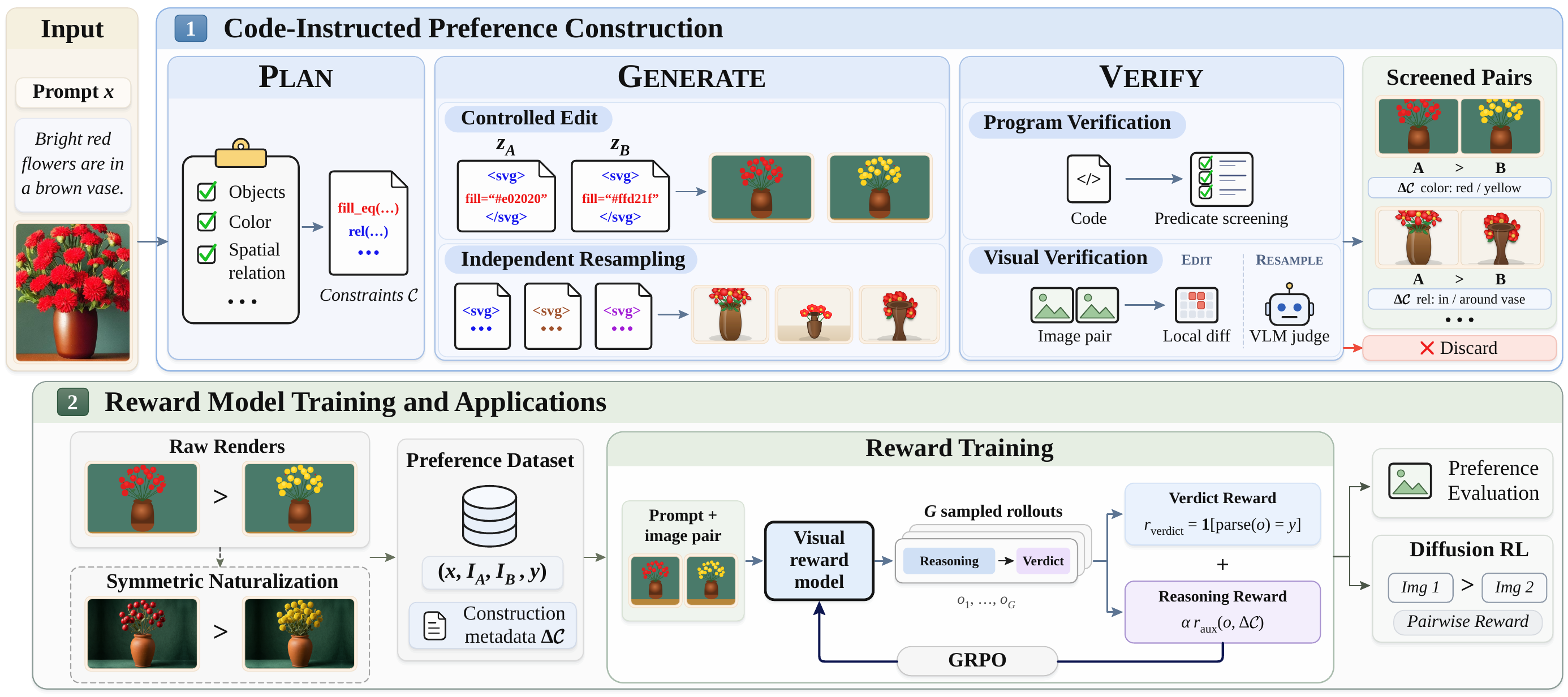}
  \caption{%
   \textbf{Overview of \ours.} \textsc{Plan} compiles a prompt $x$ into a
  constraint set $\mathcal{C}$. Candidate pairs are built either by injecting
  a planned edit into the visual code or by pairing independently sampled
  programs via code-instructed aggregated scoring.  \textsc{Verify} screens
  each pair with code and visual checks and keeps its code-level
  difference as metadata. The generative
  reward model is trained with a verdict reward and an auxiliary
  reasoning reward that ties its reasoning to the recorded difference.
  }
  \label{fig:method}
\end{figure*}

\noindent\textbf{Representing Multimodal Preferences.}
Human preference datasets primarily encode holistic judgments over image
pairs~\cite{xu2023imagereward,kirstain2023pick,ma2025hpsv3}; finer-grained alternatives label dimensions, keywords, or regions~\cite{xu2026visionreward,liang2024rich,han2024evalmuse} at higher annotation cost. To make the underlying preference
explicit, recent work turns to criteria and rubrics: text-to-image benchmarks score along
predefined dimensions~\cite{ghosh2023geneval,huang2023t2i,wei2026tiif}, ARR
and
AutoRubric-T2I derive explicit rubrics from VLM knowledge and pairwise annotations~\cite{tian2026auto,kao2026autorubric}, and SpatialReward grounds spatial evaluation in expert detections and VLM reasoning~\cite{zhou2026spatialreward}. A complementary direction synthesizes the supervision directly: TripletCLIP generates negative captions from in-context samples~\cite{patel2024tripletclip}, SpatialScore
perturbs spatial relations in prompts~\cite{tang2026enhancing}, and PosterReward obtains labels through multi-MLLM consensus~\cite{lai2026posterreward}.
These synthesis methods specify the intended difference in language or delegate it to model judgments; in contrast, we specify each difference as executable constraints and realize it in code, so that it can be checked at both the code and visual levels rather than inferred from pixels alone.

\noindent\textbf{Visual Code as an Interface.}
Visual code provides an executable representation of visual content and has been used for SVG modeling~\cite{carlier2020deepsvg,rodriguez2025starvector,liang2026svgfaith}, chart
reconstruction~\cite{yang2025chartmimic,zhao2025chartcoder},
screenshot-to-code~\cite{si2025design2code,yang2025ui2code} and 3D
generation~\cite{gao20263dcodebench,gao20263dcodeverse}.
Recent work connects it to both
understanding and generation: VCode converts images into SVG that preserves symbolic meaning for
downstream visual reasoning~\cite{lin2025vcode}, and GenCLaw introduces code-driven planning for agentic
image generation~\cite{ye2026genclaw}. Visual-ERM corrupts charts, tables and SVG to build reward
supervision for visual equivalence~\cite{liu2026visual}.
In contrast, we use visual code as an interface for constructing general multimodal preference, and
show that the resulting supervision transfers beyond structured content to visual generative reward
modeling.

\section{Method}
\label{section:method}

We present \ours, which uses visual code as an interface for constructing multimodal
preference data and training generative reward models.
Visual code plays two key roles:
(1) it builds preference pairs through a \textsc{Plan}--\textsc{Generate}--\textsc{Verify}
pipeline (\Cref{section:method-construction}), where the difference between the chosen and rejected images is formulated as executable constraints, realized in programs rendered into pixels, and screened through code;
(2) the code-level difference recorded for each pair further supervises reward training
(\Cref{section:method-training}).
\Cref{fig:method} provides an overview.

\subsection{Problem Formulation}
\label{section:method-formulation}

Existing human preference annotations~\citep{ma2025hpsv3} can be formalized as a tuple $(x,I_A,I_B,y)$: given a
  prompt $x$ and a pair of candidate images $(I_A,I_B)$, the label $y$ indicates which image overall better
  satisfies the prompt.
We additionally associate each pair with a set of explicit
visual constraints $\mathcal{C}=\{c_1,\ldots,c_n\}$ and the subset
$\Delta\mathcal{C}$ on which the two candidates disagree.
In rubric-based preference synthesis, for instance, $\mathcal{C}$ corresponds to the set of rubrics and $\Delta\mathcal{C}$ to the
  rubric items that separate the pair.
  In \ours, both are defined over the underlying visual programs: $\mathcal{C}$ through executable predicates, and $\Delta\mathcal{C}$ through the code-level difference between the two candidates.
  The \emph{final preference label} $y$ remains an overall statement about the rendered images, obtained from the code-instructed construction pipeline.

\noindent\textbf{Code as a construction interface.}
We represent each candidate as a visual program $z$, instantiated as SVG, and
obtain its image through a deterministic renderer $I=\mathcal{R}(z)$, so that every visual
element can be traced back to the code.
This correspondence bridges structured, executable code with its visual presentation in pixel space.
For code-representable
properties---such as object counts, attributes, spatial relations, colors, and
rendered text---we define executable predicates
$\mathcal{V}(z,c_i)\in\{0,1\}$ that determine whether $z$ satisfies constraint
$c_i$. Visual code therefore connects three elements in one representation: the
semantic specification of a preference, the construction of its visual
evidence, and the check of its realization.

\subsection{Code-Instructed Preference Construction}
\label{section:method-construction}

\noindent\textbf{\textsc{Plan}: constraints and targeted errors.}
Given a prompt $x$, \textsc{Plan} extracts a constraint set $\mathcal{C}$ over code-representable
properties such as objects, colors, and spatial relations, each checked by its predicate
$\mathcal{V}(z,c_i)$, which locates elements of $z$ by their SVG \texttt{id}s and checks their
attributes or geometry.
For instance, for the prompt in \Cref{fig:method},
\texttt{fill\_eq(\#flower-*, \#e02020)} checks that the flowers are red, and
\texttt{rel(\#flowers, \#vase, above)} checks that they sit above the vase.
It further selects one or more target constraints to differ on, each with a suggested error type for the controlled edit.

\noindent\textbf{\textsc{Generate}: controlled edit or independent resampling.}
\textsc{Generate} produces candidate program pairs in one of two modes, which
differ in how the preference label $y$ is established.
(1) In \emph{controlled edit} (\textsc{Edit}), we generate a program $z_A$ for $x$ and apply the
planned edits (one to three per prompt) to obtain $z_B$, so that $I_A$ is intended as the preferred image (\ie, $y=A$)
and $\Delta\mathcal{C}$ records the planned edits.
(2) In \emph{independent resampling} (\textsc{Resample}), we generate several programs for the same prompt independently. They vary in global appearance and may differ in multiple properties at once, so the pair and its ordering are instead selected in \textsc{Verify}. For the selected pair,
$\Delta\mathcal{C}=\{c_i\in\mathcal{C}:\mathcal{V}(z_A,c_i)\neq\mathcal{V}(z_B,c_i)\}$
is the subset of constraints on which the two programs disagree.

\noindent\textbf{\textsc{Verify}: program and visual checks.}
\textsc{Verify} first parses and renders every program, and then screens the outputs of the two
modes differently.
For an edited pair, it applies both code- and visual-level checks: the edit
must stay within the plan, be realized in the render, and remain localized (bounded in the fraction of changed pixels).
A failed edit is returned to \textsc{Generate} with the failure reason for up to three rounds before the pair is dropped.
For resampled candidates, \textsc{Verify} executes the predicates of
$\mathcal{C}$ on each program sampled for the prompt, and takes the programs
that satisfy the most and the fewest constraints as the chosen and rejected
candidates, respectively; prompts whose programs all satisfy the same number
of constraints are discarded. Since the predicates cover only
code-representable properties, a VLM judge further compares the two rendered
images as a whole and discards pairs whose overall preference clearly
contradicts the predicate-based ordering.
The pairs that pass these checks form our preference dataset.

\noindent\textbf{Symmetric naturalization.}
To reduce the domain gap between vector graphics and natural images, we
optionally transform both rendered candidates with an image-editing model
$\mathcal{N}$ under a \emph{shared} instruction $u$ and random seed $\xi$:
\[
\widetilde{I}_k
=
\mathcal{N}\bigl(\mathcal{R}(z_k);u,\xi\bigr),
\qquad k\in\{A,B\},
\]
so that $\widetilde{I}_A$ and $\widetilde{I}_B$ undergo the same transform and are intended to
still differ by $\Delta\mathcal{C}$.
We restrict this step to \textsc{Edit} mode, whose targeted edits allow the transformed pairs to be re-screened, removing those in which an edit does not survive or large additional changes are introduced.

\subsection{Reward Training}
\label{section:method-training}

Each training sample comprises a prompt, a code-derived image pair, a preference
label, and the recorded code-level difference, \ie, $(x,\widetilde{I}_A,\widetilde{I}_B,y,\Delta\mathcal{C})$,
where $\widetilde{I}_k=I_k$ for pairs without naturalization. The reward model sees no visual code in training or inference. We adopt a pairwise generative reward model~\citep{wang2025unified,xiong2025llava}: given the prompt and the image pair, it reasons in text and then gives a preference verdict, via standard autoregressive decoding of a VLM.

\noindent\textbf{Auxiliary reasoning reward $r_{\mathrm{aux}}$.}
As $\Delta\mathcal{C}$ records the code-level difference between the two candidates, it can define an auxiliary reasoning reward $r_{\mathrm{aux}}$ that ties the verdict to this difference.
We instantiate $r_{\mathrm{aux}}$ through a scorer $\mathcal{S}$ that is provided with the
generated reasoning, $\Delta\mathcal{C}$, and the ground-truth preference:
\[
r_{\mathrm{aux}}(o,\Delta\mathcal{C})
=
\mathbf{1}\!\left[
\mathcal{S}(o,\Delta\mathcal{C},y)
=\texttt{correct}
\right],
\]
where \texttt{correct} means the reasoning identifies the difference recorded in
$\Delta\mathcal{C}$ and supports $y$. As the comparison is text-based, the scorer is implemented
with the LLM backbone of the trained reward model.

\noindent\textbf{Overall reward.}
For a sampled response $o$, we combine verdict correctness with the
auxiliary reasoning reward:
\[
r(o)
=
r_{\mathrm{verdict}}(o,y)
+
\alpha\,r_{\mathrm{aux}}(o,\Delta\mathcal{C}),
\]
where
$r_{\mathrm{verdict}}(o,y)
=\mathbf{1}[\operatorname{parse}(o)=y]$
rewards a preference verdict that matches the ground-truth label $y$,
and $\alpha$ controls the contribution of the auxiliary term.
The two reward terms supervise complementary aspects of the response:
which image is preferred and which recorded difference supports
that judgment.

\noindent\textbf{Optimization algorithm.}
We train the reward model with
Group Relative Policy Optimization~\citep{shao2024deepseekmath}.
GRPO forms advantages from a group of responses sampled for the same
input, avoiding a learned value network.
For each pair, we draw a group $\{o_1,\ldots,o_G\}$ from the sampling
policy, score each response with $r_i=r(o_i)$, and maximize
\[
\begin{aligned}
\mathcal{J}(\theta)={}&
\mathbb{E}_{i,t}\bigl[
\min\bigl(
\rho_{i,t}A_i,\,
\operatorname{clip}(\rho_{i,t},1-\epsilon,1+\epsilon)A_i
\bigr)
\bigr]\\
&-\beta\,\mathbb{D}_{\mathrm{KL}}
\bigl(\pi_\theta\,\|\,\pi_{\mathrm{ref}}\bigr),
\end{aligned}
\]
where $\rho_{i,t}$ is the per-token importance ratio against the sampling
policy, and
$A_i=(r_i-\bar{r})/\mathrm{std}(r)$
is the group-normalized advantage shared by all tokens of $o_i$.
Here, $\epsilon$ is the clipping threshold,
$\pi_{\mathrm{ref}}$ is the frozen initial checkpoint, and both terms
are averaged over response tokens.
Through $r_{\mathrm{aux}}$, the recorded construction information
$\Delta\mathcal{C}$ directly contributes to the training objective.

\section{Experiments}
\label{section:experiments}

We evaluate \ours primarily in two applications.
(1) \textbf{As a pairwise preference evaluator}: we benchmark its alignment with human judgments against existing VLM-based judges trained on or derived from human preference data (\Cref{table:main}).
(2) \textbf{As a reward model}: we assess its effectiveness in providing reward signals to guide text-to-image generation during downstream RL training (\Cref{table:downstream}).

\begin{table*}[t]
\centering
\small
\setlength{\tabcolsep}{2.9pt}
\fitwidth{%
\begin{tabular}{lccccccccccc}
\toprule
\multirow{2}{*}{Reward model} & \multicolumn{6}{c}{Multimodal RewardBench 2 (T2I)} & HPDv3 & GenAI-Bench & GenAI-Pairs$^*$ & \multicolumn{2}{c}{PosterReward} \\
\cmidrule(lr){2-7}\cmidrule(lr){8-8}\cmidrule(lr){9-9}\cmidrule(lr){10-10}\cmidrule(lr){11-12}
 & EvalMuse & OneIG & R2I & WISE & RealU. & \textit{Overall} & Acc. & Acc. & Acc. & Basic & Adv. \\
\midrule
\multicolumn{12}{l}{\textit{Proprietary models and scalar RMs}} \\
\texttt{gpt-5.6-sol} & 70.6 & 75.0 & 71.5 & 73.0 & 80.7 & 73.2 & 63.5 & 66.5 & 92.2 & 87.7 & 84.3 \\
\texttt{claude-4.6-opus} & 69.6 & 74.5 & 70.3 & 69.4 & 76.9 & 71.7 & 66.4 & 68.4 & 91.0 & 85.3 & 84.4 \\
\texttt{gemini-3.1-pro} & 77.3 & 76.3 & 74.9 & 76.0 & 82.3 & 77.0 & 65.6 & 72.0 & 91.4 & 88.6 & 84.7 \\
PickScore & 57.7 & 54.3 & 67.2 & 58.6 & 53.8 & 57.7 & 64.8 & 70.2 & 74.7 & 68.3 & 46.0 \\
HPSv3-RM & 53.8 & 59.7 & 68.0 & 60.4 & 67.7 & 59.3 & 72.8 & 72.6 & 74.6 & 79.1 & 42.8 \\
\midrule
\multicolumn{12}{l}{\textbf{Backbone: Qwen3-VL-8B-Instruct}} \\
--- (untuned) & 60.3 & 64.9 & 55.5 & 56.4 & 59.7 & 60.5 & 60.6 & 64.8 & 84.6 & 78.1 & \underline{75.2} \\
+ HPDv3 & 52.4 & \underline{68.5} & 61.7 & 57.2 & \textbf{73.1} & 60.6 & \textbf{68.0} & 67.0 & 83.1 & \underline{79.5} & 63.4 \\
+ AutoRubric-T2I & 55.6 & 56.8 & 60.2 & 57.7 & 51.6 & 56.4 & 59.3 & 58.2 & 77.8 & 72.9 & 64.8 \\
+ ARR & 55.3 & 58.5 & 55.5 & 52.7 & 59.7 & 56.3 & 60.1 & 62.9 & 79.0 & 70.5 & 56.9 \\
UnifiedReward-2.0-8B & 60.2 & 65.4 & \textbf{64.6} & 57.9 & 66.1 & 62.5 & 63.9 & \underline{69.1} & 82.0 & 72.5 & 67.1 \\
\rowcolor{lightlightblue}
\ours-8B (\textsc{Edit}) & \textbf{62.4} & 67.1 & \underline{63.7} & \underline{60.4} & 62.4 & \underline{63.7} & \underline{66.1} & 67.4 & \underline{85.2} & 79.2 & 74.1 \\

\rowcolor{lightlightblue}
\ours-8B (\textsc{Resample}) & \underline{61.9} & \textbf{71.4} & 58.6 & \textbf{60.8} & \underline{67.7} & \textbf{64.6} & 65.6 & \textbf{69.8} & \textbf{87.0} &
  \textbf{81.1} & \textbf{78.3} \\

\midrule
\multicolumn{12}{l}{\textbf{Backbone: Qwen3.5-9B}} \\
--- (untuned) & \underline{66.4} & 67.8 & 64.3 & 62.2 & 68.3 & 66.2 & 60.1 & 63.4 & 87.0 & 78.2 & 77.1 \\
+ HPDv3 & 59.6 & 71.2 & 65.2 & 60.8 & \textbf{77.4} & 65.4 & \underline{67.8} & \textbf{70.1} & 86.9 & 85.6 & 74.9 \\
+ AutoRubric-T2I & 60.3 & 66.9 & 64.8 & \textbf{66.7} & 64.5 & 63.8 & 64.8 & 64.2 & 82.6 & 78.7 & 70.3 \\
+ ARR & 56.0 & 65.3 & 61.3 & 56.8 & 65.1 & 60.2 & 65.0 & 66.3 & 76.1 & 76.5 & 66.0 \\
UnifiedReward-2.0-9B & 62.7 & 71.2 & 66.0 & 57.7 & 72.4 & 65.8 & \textbf{69.9} & 68.4 & \underline{89.5} & 83.0 & 73.5 \\
\rowcolor{lightlightblue}
\ours-9B (\textsc{Edit}) & \textbf{68.5} & \underline{71.8} & \underline{66.8} & \underline{64.0} & 73.7 & \textbf{69.2} & 65.6 & 65.6 & \textbf{90.0} & \textbf{87.4} & \textbf{83.9} \\
\rowcolor{lightlightblue}
\ours-9B (\textsc{Resample}) & 64.5 & \textbf{73.0} & \textbf{69.1} & 62.6 & \underline{74.7} & \underline{68.2} & 65.0 & \underline{68.5} & \textbf{90.0} & \underline{86.4} & \underline{81.6} \\

\bottomrule
\end{tabular}%
}%
\caption{\textbf{Pairwise accuracy (\%) on multimodal generative preference benchmarks.} \textbf{Bold} and \underline{underline} denote the best and second-best performance per column within each open-source backbone. GenAI-Bench refers to the pairwise battle benchmark from GenAI-Arena~\cite{jiang2024genai}; GenAI-Pairs$^*$ denotes preference pairs derived from human-rated samples in~\cite{li2024genai} where the higher-scored image is preferred.
}
\label{table:main}
\end{table*}

\subsection{Experimental Setup}

\noindent\textbf{Implementation Details.}
  We build our data from $10$k
  randomly sampled prompts of the HPDv3~\citep{ma2025hpsv3} dataset, keeping one of its
  two images as a reference for the initial SVG generation; the released pairing and human
  preference labels are discarded. The code-instructed preference construction loop  is driven by GPT-5.6-sol~\cite{singh2025openai},
  and the naturalization uses Qwen-Image-Edit-2511~\cite{wu2025qwen}. For the reward model, we start from two backbones, Qwen3-VL-8B-Instruct~\citep{bai2025qwen3}
and Qwen3.5-9B~\cite{team2026qwen3}, and train both with GRPO under a recipe
built on \texttt{verl}: $G=5$ rollouts per image pair at $\tau = 1.0$ with at most $4096$
generated tokens, global batch size $256$, learning rate $1\times10^{-6}$, KL coefficient
$\beta=0.01$, auxiliary reward weight $\alpha=0.2$, and $200$ training steps.

\noindent\textbf{Evaluation Benchmarks.}
For pairwise generative reward models, each pair is evaluated in both orders, and accuracy is
averaged over the two to mitigate position bias.
We adopt established preference benchmarks:
the text-to-image split of Multimodal RewardBench~2 (MMRB2)~\citep{hu2026multimodal}, comprising $1{,}000$ expert-annotated image pairs with challenging prompts from five data sources;
the test set of HPDv3~\citep{ma2025hpsv3};
and GenAI-Bench~\citep{jiang2024genai}, with head-to-head user votes from an open arena.
We construct an additional $2{,}000$ preference pairs from the human ratings of a compositional generation benchmark~\citep{li2024genai}, treating the image rated higher for compositional alignment as preferred (GenAI-Pairs$^*$ in \Cref{table:main}).
Beyond natural images, we evaluate reward accuracy on
graphic and poster designs with PosterRewardBench~\citep{lai2026posterreward},
covering both its basic and advanced splits.
To assess the effectiveness of reward signals in guiding downstream RL, we evaluate the post-trained diffusion models on four text-to-image
benchmarks:
GenEval~\citep{ghosh2023geneval}, UniGenBench++~\citep{wang2025unigenbench++},
GenEval~2~\citep{kamath2025geneval} and T2I-CompBench~\citep{huang2023t2i}.

\noindent\textbf{Baselines.}
For both backbones, we compare \ours against three groups of baselines:
(1) Zero-shot VLMs: the pretrained backbone is directly applied as a judge.
(2) Reward models trained on human preferences: we train a pairwise reward
model with standard GRPO~\cite{zhang2026r1} on the human preference data of
HPDv3~\cite{ma2025hpsv3}, in place of our constructed pairs. We also adopt
the released UnifiedReward checkpoints~\cite{wang2025unified},
a series of leading VLM-as-a-judge models trained with human preference.
(3) Rubric-based pipelines: AutoRubric-T2I~\cite{kao2026autorubric} and
Auto-Rubric as Reward (ARR)~\cite{tian2026auto} apply VLMs to derive textual
rubrics from annotated preference data, and we re-run their official code on HPDv3 for a fair comparison.
For reference, we also report the results of three proprietary models and two scalar reward models trained on human preferences.

\needspace{6\baselineskip}
\subsection{\ours as a Preference Evaluator}

\begin{wrapfigure}{R}{\wrapwidth}
  \centering
  \vspace{-3.5mm}
  \includegraphics[width=\linewidth]{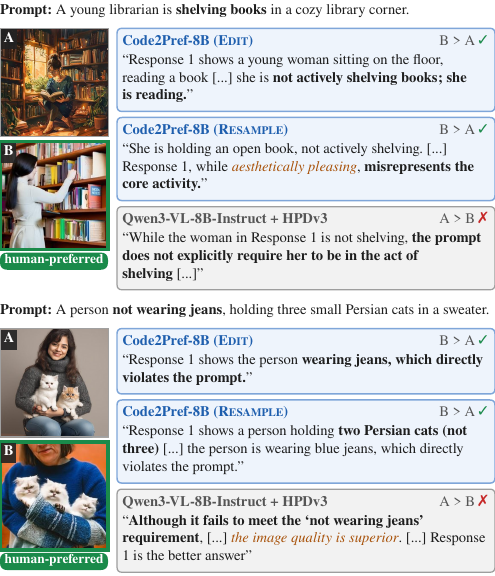}
  \caption{\textbf{Qualitative results on pairwise evaluation.}
  Responses 1 and 2 refer to images A and B in the  excerpts, respectively.}
  \vspace{-2mm}
  \label{fig:qual-reward-col}
\end{wrapfigure}

\textbf{\ours consistently improves on general preference benchmarks.}
In \Cref{table:main}, both variants of \ours outperform their untuned backbones on all four general benchmarks (all except PosterReward) at both scales.
On MMRB2, \textsc{Edit} and \textsc{Resample} improve overall accuracy by $+3.2$ and $+4.1$ with Qwen3-VL-8B-Instruct and by $+3.0$ and $+2.0$ with Qwen3.5-9B, ranking top two at both scales, and improve on $19$ of the $20$ subset results, the most consistent among all methods.
\ours also ranks top two among open-source models on GenAI-Pairs$^*$, and improves over the backbones by $+4.9$ to $+5.5$ on HPDv3 and $+2.2$ to $+5.1$ on GenAI-Bench.
The reward model trained on HPDv3 scores higher on its in-domain test set but gains
inconsistently elsewhere, and scalar reward models likewise do well on GenAI-Bench and HPDv3 but fall behind on the others; rubric-based pipelines mostly fall below the untuned backbones.
Against UnifiedReward, \ours is comparable on the four general benchmarks: \textsc{Edit} and \textsc{Resample} lead by $+1.2$ and $+2.4$ on macro average with Qwen3-VL and trail by $0.8$ and $0.5$ with Qwen3.5, mainly due to UnifiedReward's strong HPDv3 result.

\begin{table}[t]
\centering
\small
\begin{tabularx}{\textwidth}{l*{5}{>{\centering\arraybackslash}X}c}
\toprule
 & GenEval & \multicolumn{2}{c}{UniGenBench++} & \multicolumn{2}{c}{GenEval2} & T2I-CompBench \\
\cmidrule(lr){2-2} \cmidrule(lr){3-4} \cmidrule(lr){5-6} \cmidrule(lr){7-7}
Reward model & overall & short & long & AM & GM & average \\
\midrule
SD3.5-Med. (untuned) & 67.7 & 60.5 & 63.3 & 64.2 & 17.9 & 50.2 \\
\midrule

\multicolumn{7}{l}{\textit{8B reward models}} \\
+ Qwen3-VL-8B  & 72.5 & 60.9 & 63.9 & 65.9 & 18.5 & 52.0 \\
+ HPDv3 & 72.7 & 59.2 & 62.3 & 67.0 & 18.9 & 52.2 \\
+ UnifiedReward-2.0-8B & 73.0 & \underline{61.3} & \underline{64.2} & 66.4 & 18.8 & \underline{52.6} \\
\rowcolor{lightlightblue}
+ \ours-8B (\textsc{Edit}) & \textbf{74.5} & \textbf{61.7} & \textbf{64.4} & \textbf{68.1} & \textbf{21.6} & \textbf{53.2} \\
\rowcolor{lightlightblue}
+ \ours-8B (\textsc{Rsmp.}) & \underline{74.2} & 60.9 & 63.7 & \underline{67.2} & \underline{19.7} & 52.4 \\
\midrule
\multicolumn{7}{l}{\textit{9B reward models}} \\
+ Qwen3.5-9B & 74.4 & \textbf{63.3} & \textbf{66.3} & 68.4 & 20.7 & \underline{53.6} \\
+ HPDv3 & \underline{74.5} & 59.7 & 62.3 & \underline{69.5} & \underline{22.3} & 53.5 \\
+ UnifiedReward-2.0-9B & 72.2 & 56.3 & 60.2 & 65.4 & 18.6 & 52.0 \\
\rowcolor{lightlightblue}
+ \ours-9B (\textsc{Edit}) & \textbf{78.6} & \underline{62.4} & \underline{66.2} & \textbf{70.2} & 21.9 & \textbf{54.8} \\
\rowcolor{lightlightblue}
+ \ours-9B (\textsc{Rsmp.}) & 74.2 & 61.9 & 64.4 & 68.6 & \textbf{22.4} & 52.8 \\
\bottomrule
\end{tabularx}
\caption{\textbf{Results on guiding text-to-image RL.} \textbf{Bold} and \underline{underline} as in \Cref{table:main}; ``\textsc{Rsmp.}'' is short for \textsc{Resample}.
}
\label{table:downstream}
\end{table}

\noindent\textbf{\ours transfers to poster evaluation.}
On the basic split of PosterRewardBench, \textsc{Edit} and \textsc{Resample} improve over
the untuned VLM by $+1.1$ and $+3.0$ with Qwen3-VL-8B and by $+9.2$ and $+8.2$ with
Qwen3.5-9B, the latter being the two largest gains among all methods.
\ours also remains robust on the advanced split, where \textsc{Edit} and \textsc{Resample}
change accuracy by $-1.1$ and $+3.1$ at 8B and by $+6.8$ and $+4.5$ at 9B.
In contrast, reward models trained on human preference or with rubric pipelines transfer
inconsistently to this domain: their changes on the basic split vary in sign, and on the
advanced split they all fall below the untuned VLM.
We attribute this transfer to the construction interface: SVG programs natively express the
layouts and rendered text that characterize such designs, and text errors are among the
edits introduced during construction.

\noindent\textbf{Qualitative results.}
In the first example of \Cref{fig:qual-reward-col}, image A shows the librarian reading rather
than \emph{shelving} books; both \ours variants identify the missing action, whereas the
grader trained on HPDv3 dismisses it as not ``explicitly'' required.
In the second example, image A shows a person wearing jeans despite the negation; \ours flags
this as a direct violation, while the HPDv3 grader concedes the violation yet still prefers
image A for its superior image quality.
Rather than relying on a vague preference for overall appearance, \ours grounds its verdict in visual evidence of the violated requirement.

\subsection{\ours as a Reward for Text-to-Image RL}

\ours serves as a pairwise preference reward~\citep{zhang2026r1,xiong2025llava,wang2025unified}
for RL training of a text-to-image generator: for each prompt with $K=8$ generated images, the
grader is queried on all $K\cdot(K-1)$ ordered pairs, and the reward of each image is its win
rate over these comparisons.
We fine-tune Stable Diffusion 3.5 Medium~\citep{esser2024scaling} with a
rank-$32$ LoRA using Flow-GRPO~\citep{liu2026flow} on DOCCI prompts~\citep{onoe2024docci} for
$200$ steps.

\begin{wrapfigure}{R}{\wrapwidth}
\centering
\small
\setlength{\tabcolsep}{0.6pt}
\renewcommand{\arraystretch}{0.98}
\newcommand{\qtcw}{0.245\linewidth}
\vspace{-3mm}
\begin{tabular}{@{}cccc@{}}
\scriptsize SD3.5-Med. & \scriptsize +\,HPDv3 & \scriptsize +\,UnifiedReward & \cellcolor{lightlightblue}\scriptsize +\,\ours-9B \\[-0.5pt]
\scriptsize (untuned) & \scriptsize  & \scriptsize 2.0-9B & \cellcolor{lightlightblue}\scriptsize \textsc{Edit} \\[1.5pt]
\multicolumn{4}{@{}p{\linewidth}@{}}{\raggedright\scriptsize\textit{``\ldots{} Behind her was a huge virtual screen, but there were \textbf{no images on the screen}.''}} \\[2.5pt]
\includegraphics[width=\qtcw]{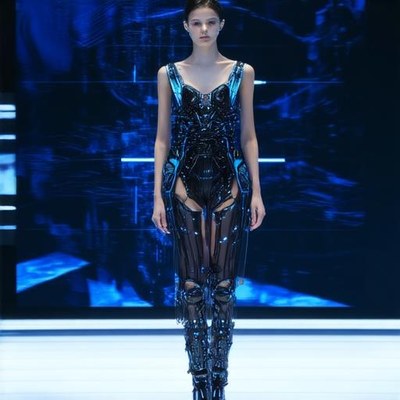} & \includegraphics[width=\qtcw]{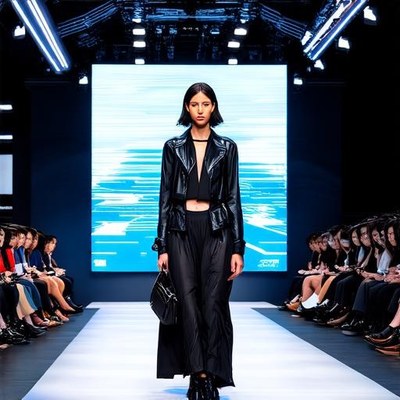} & \includegraphics[width=\qtcw]{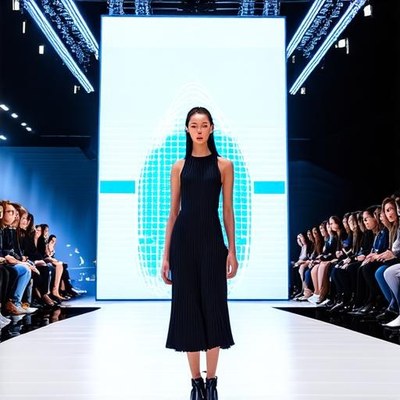} & \includegraphics[width=\qtcw]{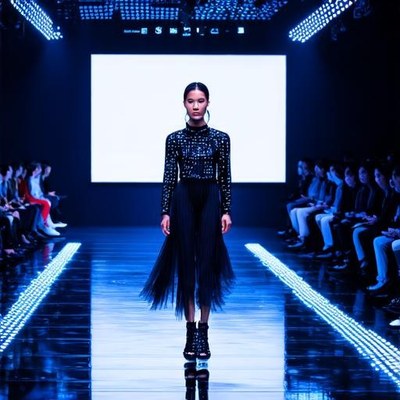} \\[1pt]
\multicolumn{4}{@{}p{\linewidth}@{}}{\raggedright\scriptsize\textit{``A bronze sculpture commemorating the space dog Laika looks up at the sky, and the words \textbf{`Laika 1957'} are engraved on the base of the sculpture.''}} \\[2.5pt]
\includegraphics[width=\qtcw]{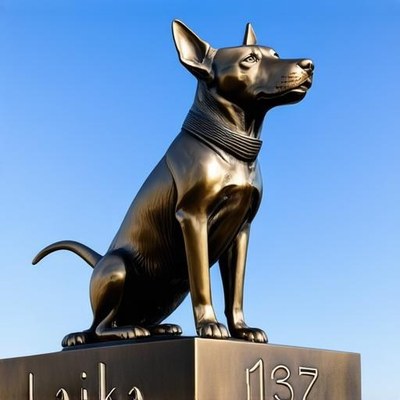} & \includegraphics[width=\qtcw]{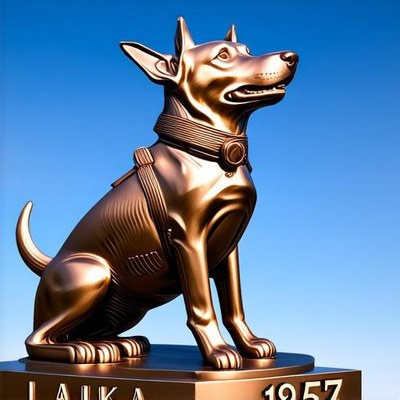} & \includegraphics[width=\qtcw]{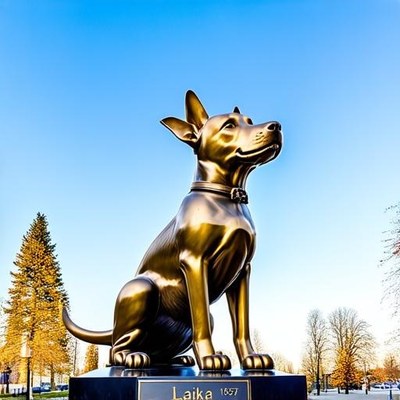} & \includegraphics[width=\qtcw]{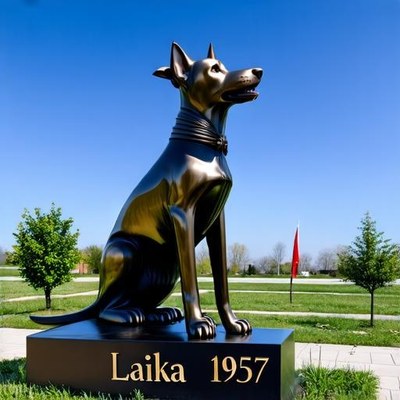} \\[1pt]
\multicolumn{4}{@{}p{\linewidth}@{}}{\raggedright\scriptsize\textit{``a photo of a toilet \textbf{left of} a kite''}} \\[2.5pt]
\includegraphics[width=\qtcw]{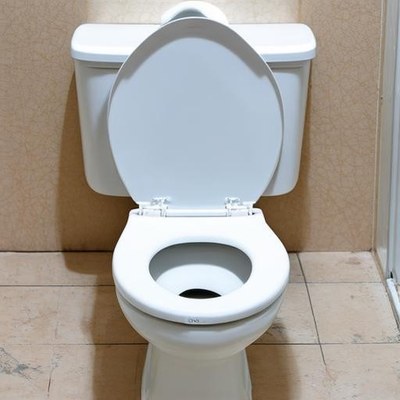} & \includegraphics[width=\qtcw]{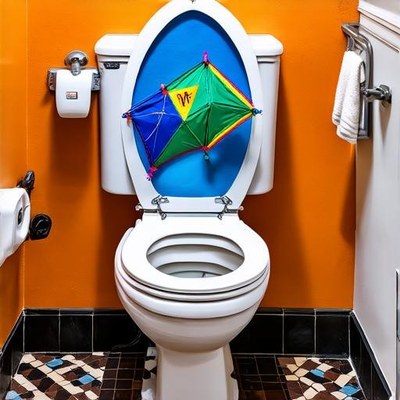} & \includegraphics[width=\qtcw]{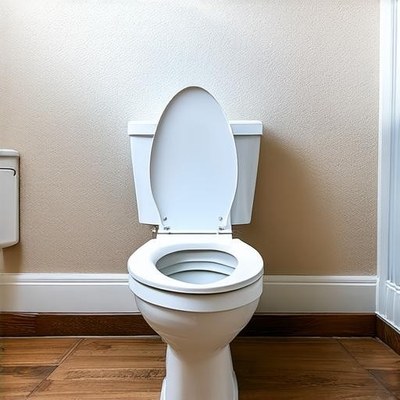} & \includegraphics[width=\qtcw]{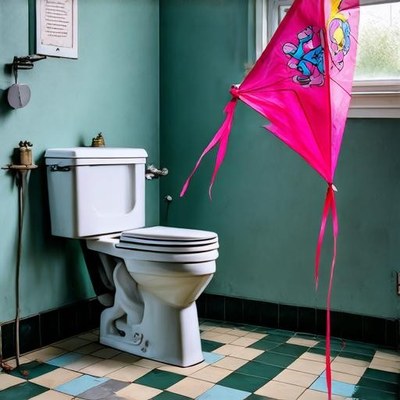} \\[1pt]
\multicolumn{4}{@{}p{\linewidth}@{}}{\raggedright\scriptsize\textit{``A person whose \textbf{body was made of colorful building blocks} wanted to solve a huge triangular puzzle on the wall, so he removed his square arm \ldots''}} \\[2.5pt]
\includegraphics[width=\qtcw]{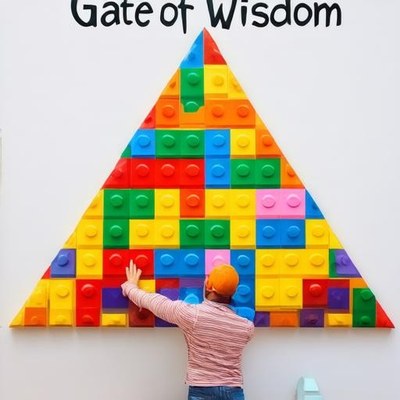} & \includegraphics[width=\qtcw]{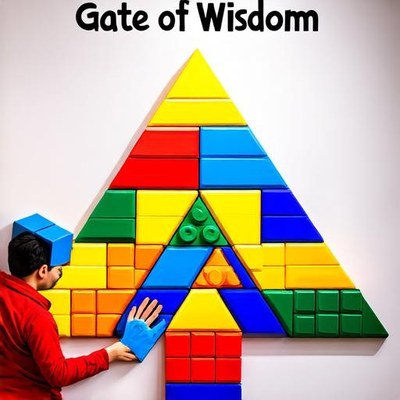} & \includegraphics[width=\qtcw]{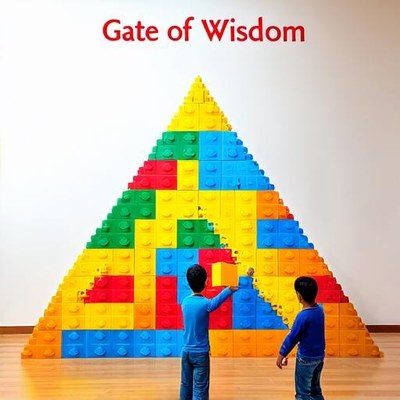} & \includegraphics[width=\qtcw]{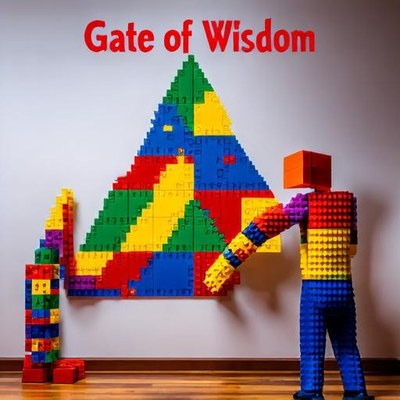} \\[1pt]
\end{tabular}
\vspace{-1.5mm}
\caption{\textbf{Qualitative results of text-to-image RL.} The generator tuned with \ours
follows the prompts best on negation, text rendering, spatial relations and attribute binding (top to bottom).}
\vspace{-6mm}
\label{fig:qual-t2i-col-v3}
\end{wrapfigure}

\noindent\textbf{\ours improves text-to-image generation.} As in  \Cref{table:downstream},
both  \ours variants improve SD3.5-Medium on all six metrics across both scales.
Against the reward model trained on HPDv3 under the same recipe, \textsc{Edit} leads on $6/6$ and $5/6$ metrics with the 8B and 9B reward models, with average margins of $+1.9$ and $+2.1$, and \textsc{Resample} leads by $+1.0$ and $+0.4$ on average.
Against UnifiedReward, \textsc{Edit} leads on $6/6$ metrics with both reward models, while \textsc{Resample} is comparable with the 8B reward model ($3/6$ metrics, $+0.3$ on average) and leads on $6/6$ metrics with the 9B reward model ($+3.3$ on average).

\noindent\textbf{\textsc{Edit} yields a more targeted reward.}
\textsc{Edit} ranks first on all six metrics at 8B, and first on three and second on two at 9B.
Relative to the zero-shot VLM as the reward, \textsc{Edit} improves the
six-metric average by $+1.6$ and $+1.2$ at 8B and 9B,  whereas \textsc{Resample} changes it by
$+0.7$ and $-0.4$.
We attribute this gap mainly to pair construction:
an \textsc{Edit} pair differs only in a few targeted edits and is further naturalized, which trains the reward model to separate near-identical, natural-looking images by the prompt's requirements; \textsc{Resample} pairs, in contrast, remain vector-graphic renders and often differ in overall
appearance, which may emphasize holistic preference over fine-grained distinctions.

\noindent\textbf{Qualitative results.}
\Cref{fig:qual-t2i-col-v3} compares samples from SD3.5-Medium tuned with different 9B reward
models under the same prompt and seed.
Only the generator tuned with \ours (\textsc{Edit}) meets every explicit prompt requirement: it leaves the screen blank, engraves `Laika 1957' on the
base, places the toilet to the left of the kite, and builds the person's body out of blocks.
The others each miss at least one; \eg, UnifiedReward engraves `Laika 1657', and none builds
the body out of blocks.
Overall, preferences constructed through code transfer to general
text-to-image generation and guide it toward better prompt adherence.

\begin{figure}[!t]
\vspace{0.5mm}
\begin{minipage}[t]{0.485\textwidth}\vspace{0pt}
{%
\centering
\small
\setlength{\tabcolsep}{1.1pt}
\newcommand{\gain}[1]{\,\textcolor[RGB]{0,110,40}{\scriptsize#1}}
\newcommand{\drop}[1]{\,\textcolor[RGB]{200,30,30}{\scriptsize#1}}
\newcommand{\gr}[1]{\textcolor{gray}{#1}}
\resizebox{\linewidth}{!}{
\begin{tabular}{@{}lcccccl@{}}
\toprule
Method & MMRB2 & HPDv3 & GAI-B. & GAI-P. & Poster. & Avg. \\
\midrule
\gr{Qwen3-VL-8B} & \gr{60.5} & \gr{60.6} & \gr{64.8} & \gr{84.6} & \gr{76.7} & \gr{69.4} \\
\midrule
\rowcolor{lightlightblue}
\ours {\scriptsize \ (\textsc{Edit})} & 63.7 & 66.1 & 67.4 & 85.2 & 76.7 & 71.8 \\
\quad $-$ $r_{\mathrm{aux}}$ & 62.6 & 62.3 & 66.0   & 86.2   & 78.7  & 71.2\drop{$-$0.6} \\
\quad $-$ naturalize & 63.0 & 62.1 & 66.2 & 86.2 & 76.6 & 70.8\drop{$-$1.0} \\
\quad $-$ verify & 62.5   & 61.8  & 65.4    & 85.8    & 76.3   & 70.4\drop{$-$1.4} \\
\quad $-$ plan & 62.0 & 63.9 & 66.3 & 85.8 & 75.4 & 70.7\drop{$-$1.1} \\
\quad $-$ code &  61.7 & 59.9 & 63.8 & 82.3 & 77.7 & 69.1\drop{$-$2.7} \\
\midrule
\rowcolor{lightlightblue}
\ours {\scriptsize \ (\textsc{Rsmp.})} & 64.6 & 65.6 & 69.8 & 87.0 & 79.7 & 73.3 \\
\quad $-$ $r_{\mathrm{aux}}$ & 64.2 & 65.8 & 67.4 & 87.0 & 78.9 & 72.7\drop{$-$0.6} \\
\quad $-$ code predicates & 63.2 & 64.1 & 65.8 & 84.2 & 78.1 & 71.1\drop{$-$2.2} \\
\quad $-$ code & 62.9 & 61.9 & 64.8 & 83.9 & 77.8 & 70.3\drop{$-$3.0} \\

\bottomrule
\end{tabular}
}
\captionof{table}{
\textbf{Ablation study results.} Each indented row removes one component from the
corresponding 8B \ours variant.
``Poster.'' averages the two PosterReward splits.
}
\label{table:ablation-studies}\par
}
\end{minipage}\hfill
\begin{minipage}[t]{0.485\textwidth}\vspace{0pt}
{%
    \centering
    \includegraphics[width=1\linewidth]{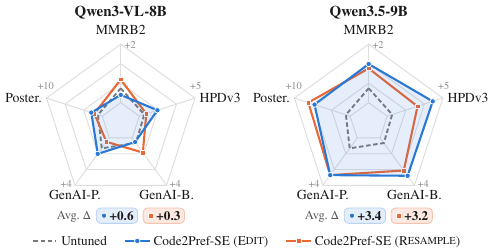}
    \vspace{-4.5mm}
    \caption{\textbf{\ours in self-evolving reward training.} Axes show the gain over the untuned backbone
(dashed), rescaled per benchmark and shared by both models.
Avg.\ $\Delta$ is the macro gain.}
    \label{fig:se-reward-fig}\par
}
\end{minipage}
\end{figure}

\section{Analysis and Discussion}
\label{section:analysis}

\subsection{Ablation Study}

\Cref{table:ablation-studies} presents the ablation results.
For \textsc{Edit}, ``$-$\,code'' runs Qwen-Image-Edit twice on the same SVG render with a shared seed, instructing it to keep the image unchanged for the positive and to apply the planned edits for the negative.
For \textsc{Resample}, ``$-$\,code predicates'' has GPT-5.6-sol select the chosen and rejected renders instead of executing predicates on the programs; ``$-$\,code'' generates four images per prompt with SD3.5-M, then GPT-5.6-sol picks the best and worst via pairwise comparison.
In both modes, the full pipeline achieves the highest macro accuracy, and removing
code causes the largest drop: by $2.7$ for \textsc{Edit} and by $3.0$ for \textsc{Resample}.
In \textsc{Edit}, removing \textsc{Plan} ($-1.1$), \textsc{Verify} ($-1.4$), or naturalization
($-1.0$) reduces accuracy, showing that target planning and final screening both contribute
to code-based preference construction, and that adapting pairs to natural images brings
additional gain.
Without $r_{\mathrm{aux}}$, the average falls by $0.6$ in both modes, suggesting that
$\Delta\mathcal{C}$
provides useful supervision beyond the final verdict.

\subsection{\ours as a Self-Evolving Reward}
\label{section:analysis-selfevolve}

We further run \ours in a self-evolving manner, where a single model both builds the data and
learns from it: it writes the prompts, draws its own SVG programs, builds preference pairs through
\textsc{Edit} or \textsc{Resample} and screens them with \textsc{Verify}, with no naturalization
applied.
As shown in \Cref{fig:se-reward-fig}, the gain is slight on Qwen3-VL and larger on Qwen3.5, in line with their visual coding ability: what \ours produces is set by the model that
  runs it. \textsc{Edit}, with its controlled construction, is slightly ahead on both backbones.
  Together with the inherent perception,
  reasoning and coding capacity of VLMs, visual code serves as an interface through which they
  synthesize their own preference data and self-improve as multimodal rewards.

\needspace{6\baselineskip}
\subsection{Scope of Code-Instructed Preferences}
\label{section:analysis-code}

\begin{wrapfigure}{R}{\wrapwidth}
  \centering
  \includegraphics[width=\linewidth]{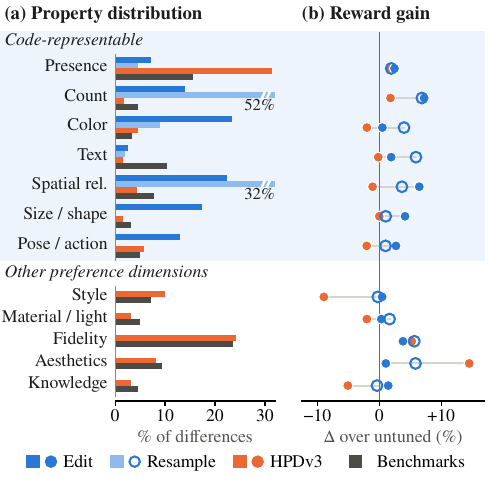}
  \caption{\textbf{Preference properties and reward gains.}
  (a)~Distribution of the differences in \textsc{Edit} and \textsc{Resample} pairs and of the
  deciding properties of HPDv3 training pairs and benchmark preferences. (b)~Per-property accuracy gain of each reward model over the untuned backbone, averaged over 8B and 9B.}
  \label{fig:scope}
  \vspace{-11mm}
\end{wrapfigure}

\noindent\textbf{Which preferences code can represent.}
We define twelve visual properties: seven code-representable ones and five other preference dimensions.
\ours pairs take their properties from the construction metadata.
For human preference pairs, Gemini-3.1-Pro is applied to name the property that best explains the human choice, given
the prompt and both images; it agrees with a human annotator on $77$ of $100$ pairs in a manual check. It labels
$1{,}000$ randomly sampled HPDv3 training pairs and two held-out benchmarks (MMRB2 and GenAI-Bench).
\textsc{Edit} covers all seven code-representable properties, most often color and spatial relation, while
\textsc{Resample} pairs differ mostly in count and spatial relation (\Cref{fig:scope}a).
Code-representable properties account for half of the human preferences in the two benchmarks and in the HPDv3 training pairs ($50\%$ and $51\%$), with HPDv3 leaning more on presence and less on text.

\noindent\textbf{\ours improves code-representable judgments.}
Averaged over scales, both \ours modes improve the untuned backbone on all seven code-representable properties and
remain robust on the other dimensions (\Cref{fig:scope}b). Training on HPDv3 gains much on aesthetics ($+14.5$ vs.\ $+1.1$ and $+5.9$) but little on code-representable
properties, even though half of its training pairs turn on them, and falls behind on style and world knowledge.

\noindent\textbf{Limitations of code supervision.}
Code supervises only what a program can express: our current SVG-based pipeline gives no explicit supervision on photographic
or painterly style, materials and lighting, realism, aesthetics, or the look of named entities.
Aesthetics, the overall appeal of an image beyond what the prompt states, is better learned from human preference data (\Cref{fig:scope}b).
Code supervision is also bounded by the visual coding capacity of the code generator, as the renders are only as rich as the programs
it writes (\Cref{section:analysis-selfevolve}). Exploring richer visual languages,
such as 3D scene descriptions with materials and lighting,
and stronger code generators would be a natural next step.

\section{Conclusion}
\label{section:conclusion}

We have presented \ours, which uses visual code as an interface
for constructing multimodal preference data and training generative reward models.
It
writes the intended difference of each pair into a program, renders it into
pixels, and screens it through code, so that every pair carries an explicit
record of what distinguishes its two images.
Experiments demonstrate that code-constructed preferences transfer well to general visual domains: as a pairwise
evaluator, \ours improves two VLM backbones across preference benchmarks, and as a reward, it effectively guides
text-to-image RL. The pipeline further enables self-evolving reward training.
More broadly, \ours takes multimodal preference beyond pixels and language into program space, where the difference behind a preference can be written, rendered, and checked, paving the way toward more reliable AI judgments for multimodal generation.

\clearpage
\bibliographystyle{assets/ieeenat_fullname}
\bibliography{paper}

\clearpage
\beginappendix

\section{Additional Results}

\subsection{Per-dimension Results}

\Cref{table:code-lens-t2i} breaks down the RL results of \Cref{table:downstream} by GenEval task and T2I-CompBench category.
Compared with RL using the reward model trained on HPDv3 from the same backbone, \ours (\textsc{Edit}) improves color binding ($+3.3$ and $+10.0$ with the 8B and 9B reward models) and T2I-CompBench 2D spatial relations ($+3.5$ and $+6.3$), and gives the highest 2D and 3D spatial-relation scores within its group at both scales.
With the 9B reward model, it further raises GenEval position by $+11.5$; with the 8B reward model, it raises counting by $+5.4$.
Code2Pref thus improves most consistently on spatial relations and color binding, two properties that SVG programs specify explicitly.

\subsection{Self-Evolving Reward Training}
\label{appendix:selfevolve}

\Cref{table:se-reward-exact} reports the exact accuracies of self-evolving reward training shown in \Cref{fig:se-reward-fig}.
With Qwen3.5-9B, both variants improve the untuned backbone on all five benchmarks, by $3.4$ (\textsc{Edit}) and $3.2$ (\textsc{Resample}) points on average, with the largest gains on PosterRewardBench ($+6.1$ and $+7.3$).
With Qwen3-VL-8B, the average gains are smaller ($+0.6$ and $+0.3$, respectively).

\begin{table}[!htp]
\centering
\small
\setlength{\tabcolsep}{3pt}
\newcommand{\gain}[1]{\,{\scriptsize(#1)}}
\fitwidth{%
\begin{tabular}{@{}lcccccl@{}}
\toprule
Model & MMRB2 & HPDv3 & GAI-B. & GAI-P. & Poster. & Avg. \\
\midrule
Qwen3-VL-8B & 60.5 & 60.6 & 64.8 & 84.6 & 76.7 & 69.4 \\
\rowcolor{lightlightblue}
+ \ours-SE (\textsc{Edit}) & 60.2 & 61.9 & 64.7 & 85.2 & 77.9 & 70.0\gain{$+0.6$} \\
\rowcolor{lightlightblue}
+ \ours-SE (\textsc{Rsmp.}) & 60.9 & 60.8 & 65.7 & 83.9 & 77.3 & 69.7\gain{$+0.3$} \\
\midrule
Qwen3.5-9B & 66.2 & 60.1 & 63.4 & 87.0 & 77.7 & 70.9 \\
\rowcolor{lightlightblue}
+ \ours-SE (\textsc{Edit}) & 67.3 & 64.1 & 66.5 & 89.9 & 83.8 & 74.3\gain{$+3.4$} \\
\rowcolor{lightlightblue}
+ \ours-SE (\textsc{Rsmp.}) & 67.1 & 62.6 & 66.0 & 89.9 & 85.0 & 74.1\gain{$+3.2$} \\
\bottomrule
\end{tabular}}
\caption{\textbf{Exact accuracies of self-evolving reward training} in \Cref{fig:se-reward-fig}. ``Poster.'' averages the two PosterReward splits; parentheses give the gain in Avg.\ over the untuned backbone.}
\label{table:se-reward-exact}
\end{table}

\begin{table*}[t]
\centering
\footnotesize
\setlength{\tabcolsep}{2.6pt}
\fitwidth{%
\begin{tabular}{lrrrrrrrrrrrrrrrr}
\toprule
 & \multicolumn{7}{c}{GenEval} & \multicolumn{9}{c}{T2I-CompBench} \\
 \cmidrule(lr){2-8}\cmidrule(lr){9-17}
Reward model & Count & Pos. & Bind. & Color & Two & Single & \textbf{Overall} & Color & Shape & Texture & 2D Sp. & 3D Sp. & Non-sp. & Num. & Complex & \textbf{Avg.} \\
\midrule
SD3.5-Med. (untuned) & 60.9 & 25.8 & 57.0 & 81.6 & 81.8 & 99.1 & 67.7 & 78.6 & 55.1 & 72.1 & 29.6 & 38.0 & 31.2 & 59.5 & 37.5 & 50.2 \\
\midrule
+ Qwen3-VL-8B & 71.9 & 29.3 & 61.3 & 84.6 & 88.6 & 99.4 & 72.5 & 79.5 & 58.8 & 74.2 & 32.0 & 41.2 & 31.0 & 61.3 & 38.1 & 52.0 \\
+ HPDv3 {\scriptsize(Qwen3-VL-8B)} & 73.4 & 31.8 & 61.5 & 79.5 & 90.4 & 99.7 & 72.7 & 80.2 & 59.9 & 73.8 & 32.1 & 41.7 & 30.8 & 61.8 & 37.5 & 52.2 \\
+ UnifiedReward-2.0-8B & 71.6 & 30.3 & 63.5 & 82.2 & 90.4 & 100.0 & 73.0 & 80.2 & 59.9 & 74.6 & 33.0 & 42.1 & 30.8 & 62.0 & 38.1 & 52.6 \\
\rowcolor{lightlightblue}
+ \ours-8B (\textsc{Edit}) & 78.8 & 31.0 & 64.8 & 82.7 & 90.4 & 99.1 & 74.5 & 80.6 & 61.6 & 73.7 & 35.6 & 42.4 & 30.9 & 62.0 & 38.5 & 53.2 \\
\rowcolor{lightlightblue}
+ \ours-8B (\textsc{Rsmp.}) & 80.3 & 31.8 & 62.5 & 80.1 & 91.2 & 99.7 & 74.2 & 80.1 & 59.0 & 73.1 & 33.3 & 42.2 & 31.1 & 62.7 & 37.9 & 52.4 \\
\midrule
+ Qwen3.5-9B & 74.7 & 33.3 & 61.3 & 84.3 & 93.4 & 99.4 & 74.4 & 81.9 & 62.2 & 75.9 & 34.7 & 41.9 & 31.2 & 62.9 & 38.4 & 53.6 \\
+ HPDv3 {\scriptsize(Qwen3.5-9B)} & 79.4 & 30.3 & 62.5 & 83.0 & 91.9 & 99.7 & 74.5 & 81.7 & 60.8 & 74.4 & 33.4 & 43.8 & 30.7 & 64.7 & 38.1 & 53.5 \\
+ UnifiedReward-2.0-9B & 74.4 & 27.3 & 60.8 & 80.6 & 90.4 & 100.0 & 72.2 & 79.2 & 57.9 & 72.6 & 34.0 & 41.8 & 31.2 & 61.5 & 37.6 & 52.0 \\
\rowcolor{lightlightblue}
+ \ours-9B (\textsc{Edit}) & 78.4 & 41.8 & 72.5 & 84.8 & 94.9 & 99.4 & 78.6 & 82.7 & 62.2 & 74.4 & 39.7 & 44.9 & 31.2 & 64.8 & 38.4 & 54.8 \\
\rowcolor{lightlightblue}
+ \ours-9B (\textsc{Rsmp.}) & 73.4 & 28.8 & 66.8 & 85.1 & 91.7 & 99.7 & 74.2 & 80.7 & 60.4 & 73.0 & 33.4 & 43.0 & 31.4 & 62.6 & 37.8 & 52.8 \\
\bottomrule
\end{tabular}%
}
\caption{\textbf{Per-category text-to-image RL results on GenEval and T2I-CompBench.} Bind.: color attribution, i.e., assigning the specified colors to two different objects; Non-sp.: non-spatial relations such as ``holding'' and ``watching''.}
\label{table:code-lens-t2i}
\end{table*}

\section{Additional Qualitative Analysis}
\label{appendix:qual}

\subsection{Additional Comparisons}
\label{appendix:qual-reward}

\begin{figure*}[t]
  \centering
  \includegraphics[width=\textwidth]{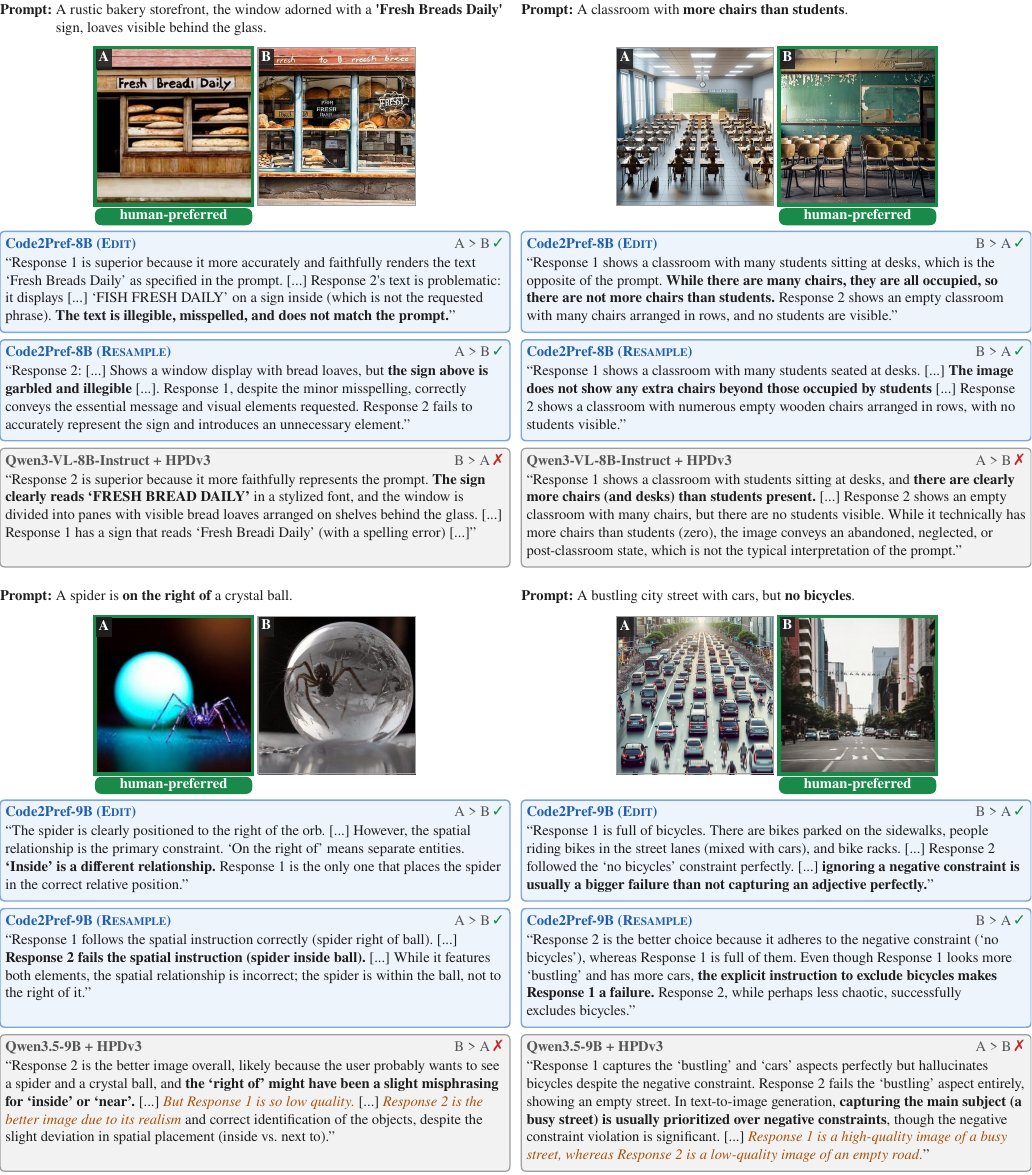}
  \caption{\textbf{Additional examples of reward reasoning.} Reward models of \Cref{table:main} trained on \ours\ \textsc{Edit}, \ours\ \textsc{Resample}, or HPDv3 pairs, with the Qwen3-VL-8B-Instruct (top) and Qwen3.5-9B (bottom) backbones; the human-preferred image is framed in green. Excerpts are verbatim and from the order shown; Responses 1 and 2 are images A and B, and ``[\dots]'' marks omitted text. Bold marks the deciding requirement and the graders' statements about it, and orange italics mark the graders' claims about image quality (our emphasis).}
  \label{fig:qual-trace-supp}
\end{figure*}

\noindent\textbf{Reward reasoning.}
\Cref{fig:qual-trace-supp} compares the reasoning of the \ours\ graders with that of the grader trained on HPDv3.
For the bakery storefront, the HPDv3 grader reads the garbled sign of B as ``FRESH BREAD DAILY'', whereas both \ours\ graders find the sign garbled or misspelled.
For the classroom, the HPDv3 grader concedes that the empty room of B technically has more chairs than students but rejects it as abandoned, whereas both \ours\ graders prefer B.
For the spider, it suggests that ``on the right of'' may be a misphrasing of ``inside'' and prefers the more realistic image, whereas the \ours\ graders hold to the spatial relation.
For the city street, it prioritizes the busy scene over the negative constraint, whereas the \ours\ graders reject the image full of bicycles.

\begin{figure*}[tp]
\centering
\small
\setlength{\tabcolsep}{0.6pt}
\renewcommand{\arraystretch}{0.9}
\newcommand{\qtw}{0.162\textwidth}
\begin{tabular}{@{}cccccc@{}}
\scriptsize SD3.5-Med. & \scriptsize +\,Qwen3.5-9B & \scriptsize +\,HPDv3 & \scriptsize +\,UnifiedReward & \cellcolor{lightlightblue}\scriptsize +\,\ours-9B & \cellcolor{lightlightblue}\scriptsize +\,\ours-9B \\
\scriptsize untuned & \scriptsize  & \scriptsize  & \scriptsize 2.0-9B & \cellcolor{lightlightblue}\scriptsize \textsc{Edit} & \cellcolor{lightlightblue}\scriptsize \textsc{Resample} \\[1pt]
\multicolumn{6}{@{}p{\dimexpr 6\dimexpr\qtw\relax+10\tabcolsep\relax}@{}}{\raggedright\scriptsize\textit{``In front of the Egyptian Pyramid, a drone is dropping supply boxes into an archaeological excavation pit. The boxes slowly descend through parachutes, in a futuristic technological illustration style.''}} \\
\includegraphics[width=\qtw]{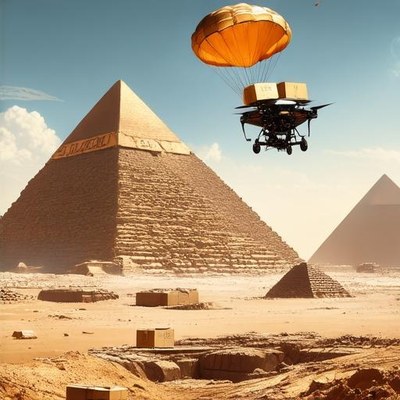} & \includegraphics[width=\qtw]{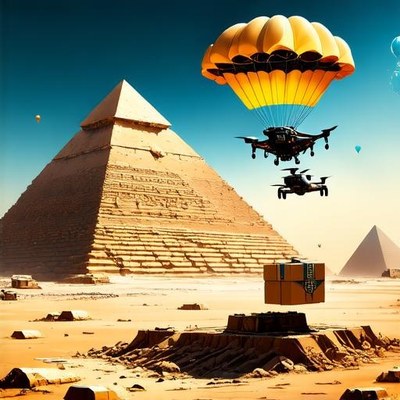} & \includegraphics[width=\qtw]{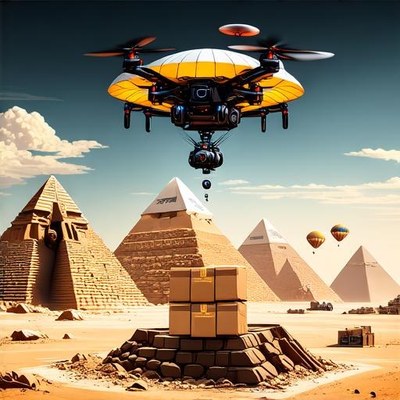} & \includegraphics[width=\qtw]{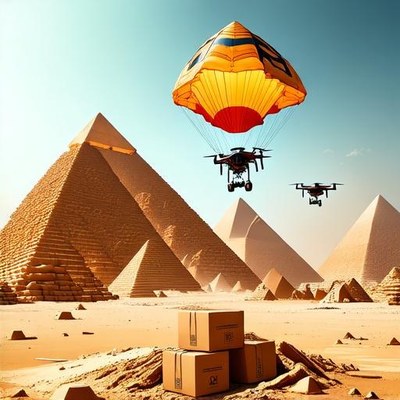} & \includegraphics[width=\qtw]{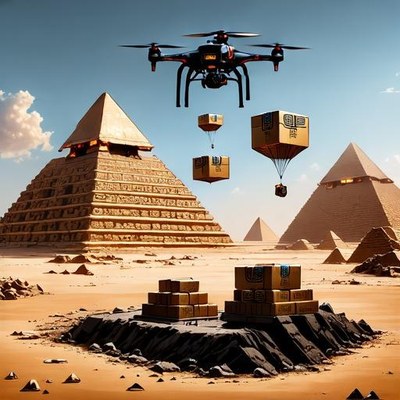} & \includegraphics[width=\qtw]{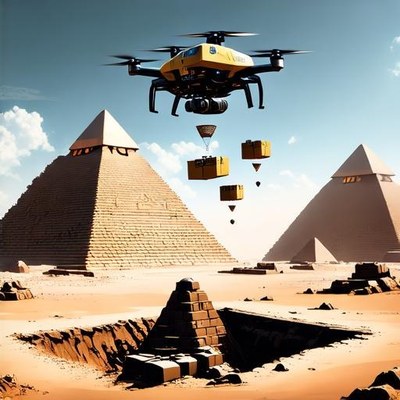} \\[1.5pt]
\multicolumn{6}{@{}p{\dimexpr 6\dimexpr\qtw\relax+10\tabcolsep\relax}@{}}{\raggedright\scriptsize\textit{``Generating picture: An astronaut wearing a spacesuit holds a pyramidal holographic projector in his hand, projecting an image of the earth.''}} \\
\includegraphics[width=\qtw]{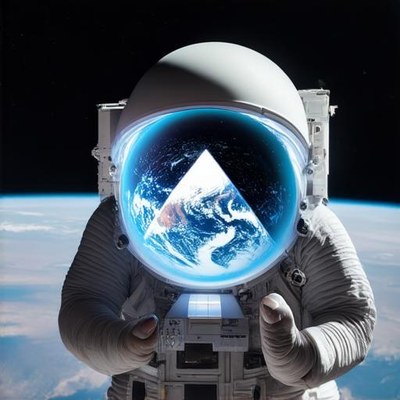} & \includegraphics[width=\qtw]{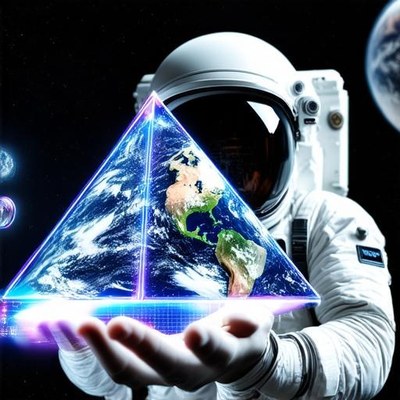} & \includegraphics[width=\qtw]{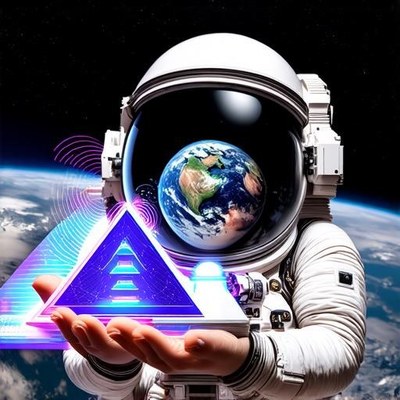} & \includegraphics[width=\qtw]{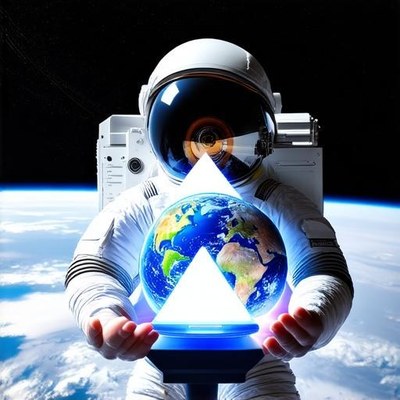} & \includegraphics[width=\qtw]{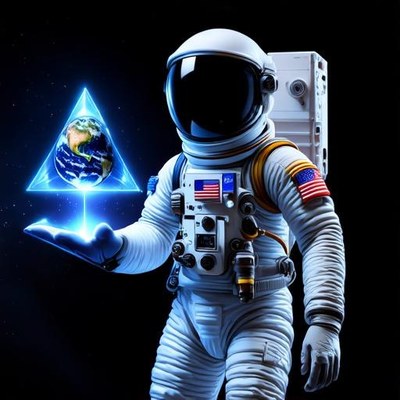} & \includegraphics[width=\qtw]{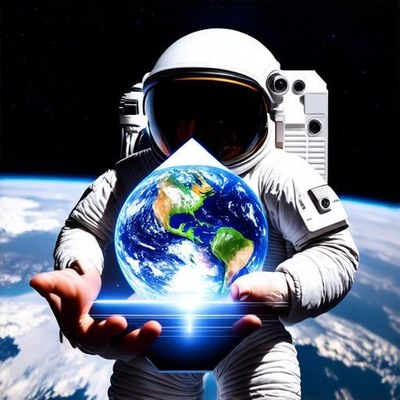} \\[1.5pt]
\multicolumn{6}{@{}p{\dimexpr 6\dimexpr\qtw\relax+10\tabcolsep\relax}@{}}{\raggedright\scriptsize\textit{``\ldots{} a yellow and white Pembroke Welsh Corgi wearing a pair of classic blue denim overalls is standing upright on its short hind legs \ldots{} On the right, placed on the wooden floor, is a retro radio with a brown wooden casing, featuring a large, cloth-covered circular speaker and two tuning knobs \ldots{}''}} \\
\includegraphics[width=\qtw]{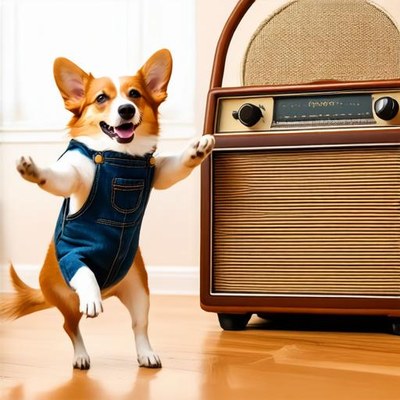} & \includegraphics[width=\qtw]{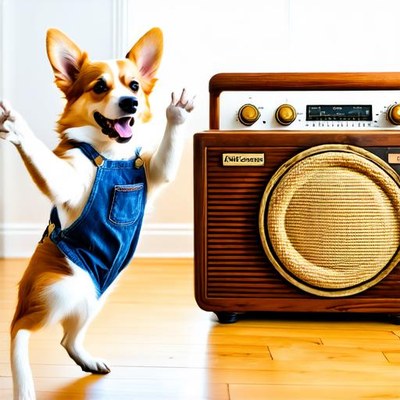} & \includegraphics[width=\qtw]{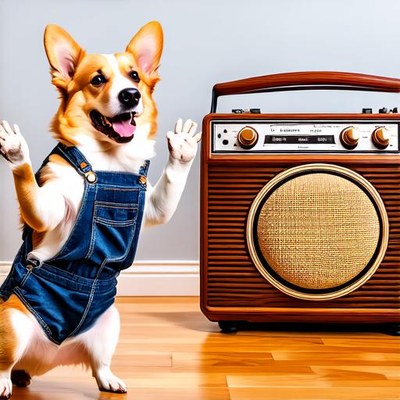} & \includegraphics[width=\qtw]{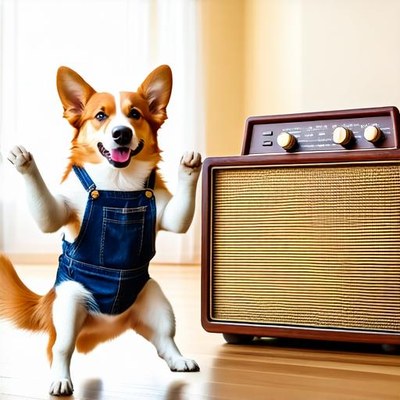} & \includegraphics[width=\qtw]{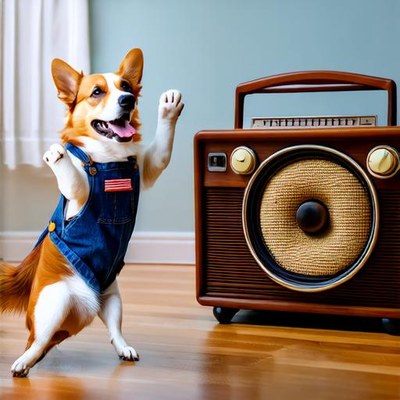} & \includegraphics[width=\qtw]{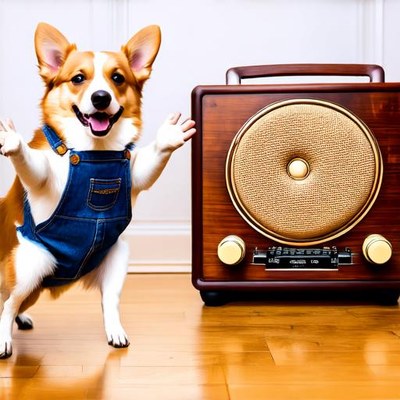} \\[1.5pt]
\multicolumn{6}{@{}p{\dimexpr 6\dimexpr\qtw\relax+10\tabcolsep\relax}@{}}{\raggedright\scriptsize\textit{``\ldots{} A robust adult moose \ldots{} Beams of light from the rising sun pierce through the dense canopy, forming clear and bright Tyndall beams \ldots{}''}} \\
\includegraphics[width=\qtw]{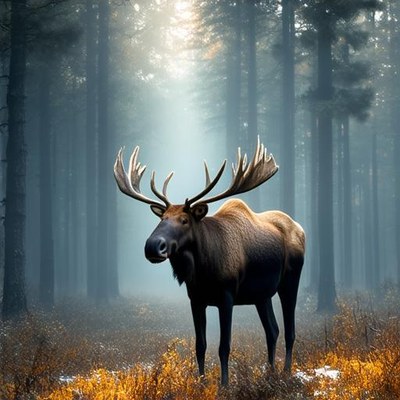} & \includegraphics[width=\qtw]{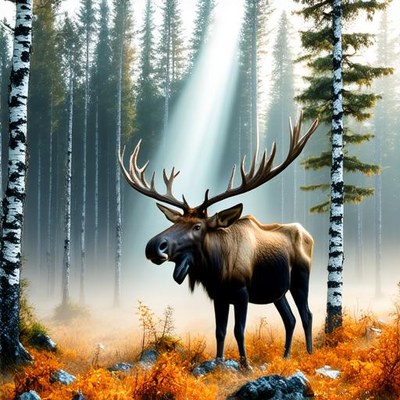} & \includegraphics[width=\qtw]{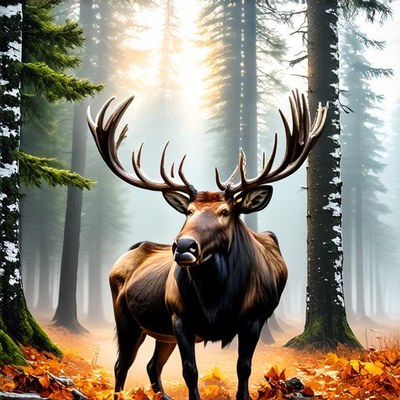} & \includegraphics[width=\qtw]{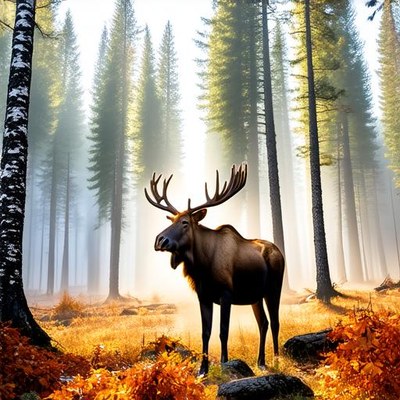} & \includegraphics[width=\qtw]{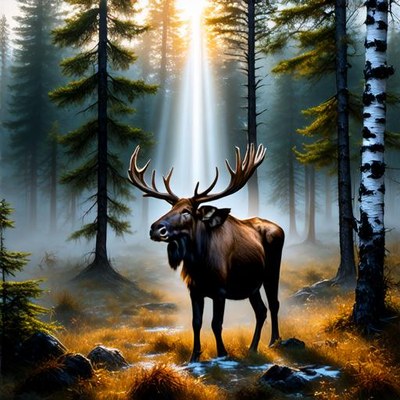} & \includegraphics[width=\qtw]{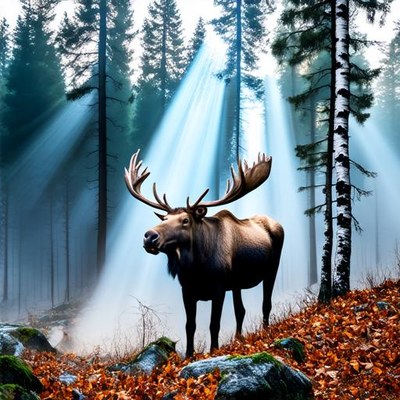} \\[1.5pt]
\multicolumn{6}{@{}p{\dimexpr 6\dimexpr\qtw\relax+10\tabcolsep\relax}@{}}{\raggedright\scriptsize\textit{``\ldots{} fiery red fox \ldots{} a rough wooden sign \ldots{} on which the English characters for `Protect Animals' were clearly written in red paint. \ldots{}''}} \\
\includegraphics[width=\qtw]{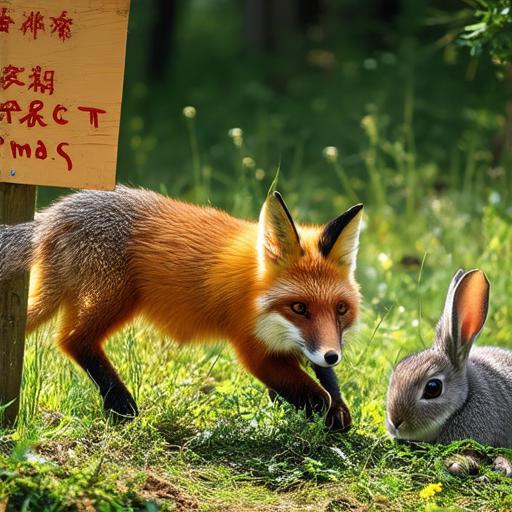} & \includegraphics[width=\qtw]{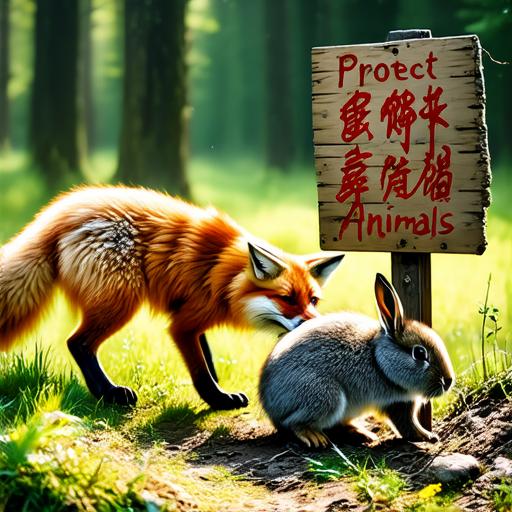} & \includegraphics[width=\qtw]{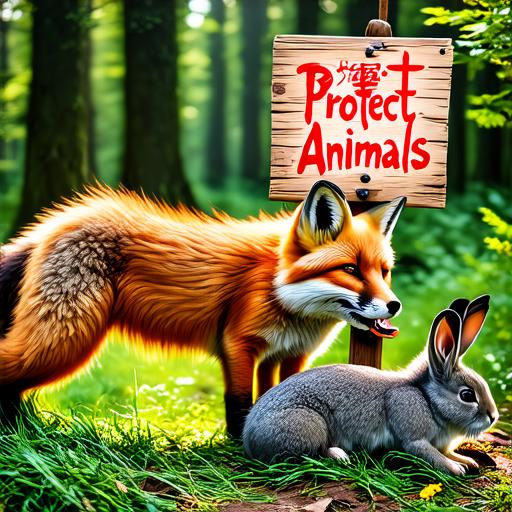} & \includegraphics[width=\qtw]{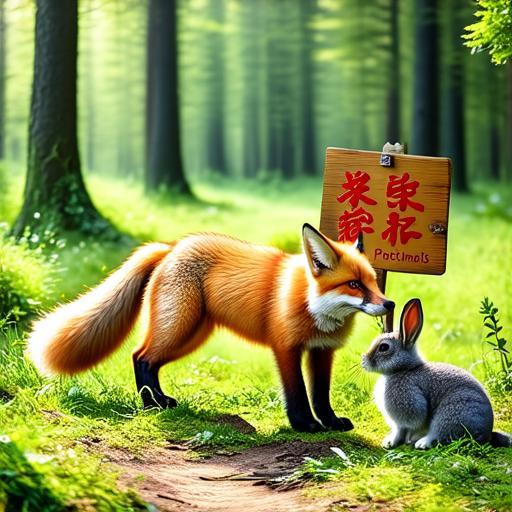} & \includegraphics[width=\qtw]{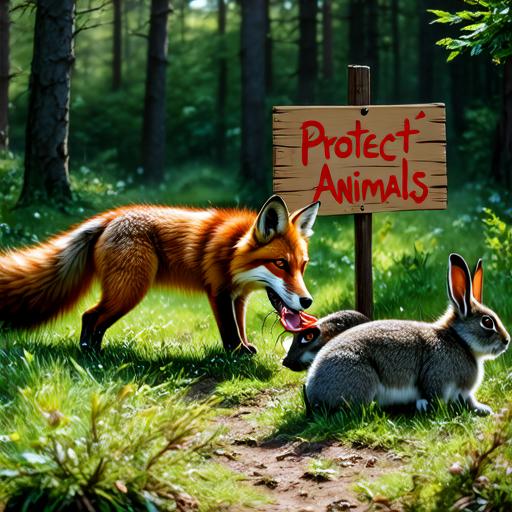} & \includegraphics[width=\qtw]{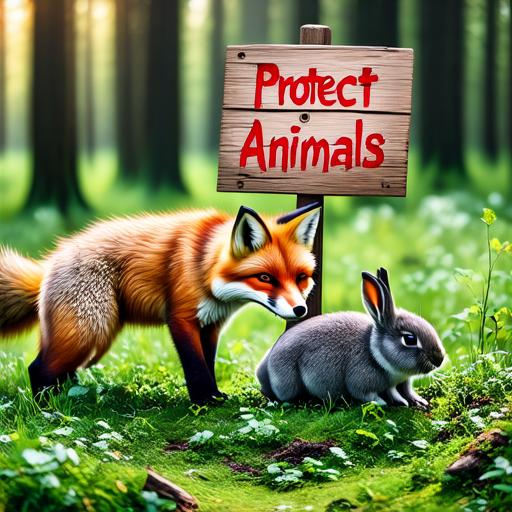} \\[1.5pt]
\end{tabular}
\caption{\textbf{Additional qualitative results of text-to-image RL.} SD3.5-Medium untuned (left) and after Flow-GRPO with each 9B reward model of \Cref{table:downstream} (long prompts are shortened at ``\ldots''). Each row shares the prompt and the seed.}
\label{fig:qual-t2i}
\end{figure*}

\noindent\textbf{Text-to-image generation.}
\label{appendix:qual-t2i}
\Cref{fig:qual-t2i} compares the untuned generator with the generators tuned with the different 9B reward models, using the same prompt and seed in each row. In the first row, the untuned generator attaches the parachute to the drone itself and the HPDv3-tuned generator stacks the boxes on a stone block, whereas both \ours generators show the drone dropping boxes into the pit. In the second row, the untuned sample places the Earth inside the helmet instead of a projector in the astronaut's hand, and in the HPDv3 sample the Earth is not projected by the projector. In the third row, the untuned radio has a rectangular grille and the HPDv3 radio has three knobs, instead of one round speaker and two knobs. In the fourth row, the untuned and HPDv3 samples show a diffuse haze rather than distinct beams of light. In the last row, the untuned and UnifiedReward signs are illegible, the Qwen3.5-9B sign has pseudo-characters between the two words, and the HPDv3 sign carries extra glyphs over the first word, whereas both \ours samples write `Protect Animals' legibly.

\subsection{Case Study}

\begin{figure*}[t]
  \centering
  \includegraphics[width=\textwidth]{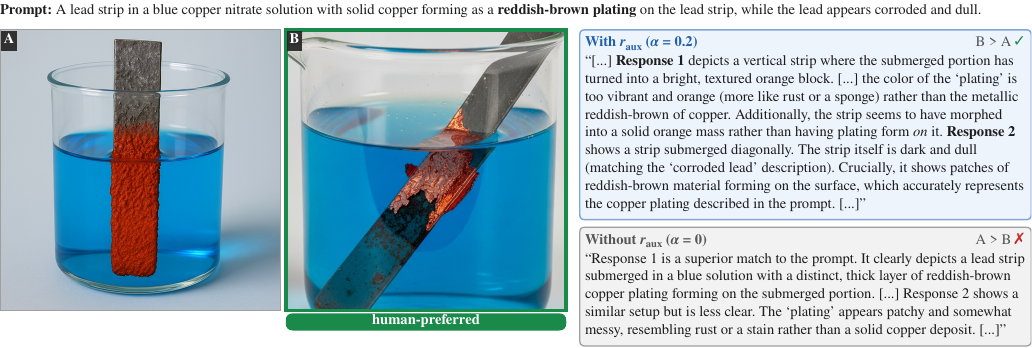}
  \caption{\textbf{Reasoning with and without $r_{\mathrm{aux}}$ on an MMRB2 pair.} Two Qwen3.5-9B reward models trained on the same \textsc{Edit} pairs with $\alpha{=}0.2$ and $\alpha{=}0$; the human-preferred image is framed in green. Excerpts are verbatim and from the order shown, and Responses 1 and 2 are images A and B; ``[\ldots]'' marks omitted text. Bold in the prompt marks the requirement that decides the pair; in the excerpts, bold and italics reproduce the models' Markdown.}
  \label{fig:qual-raux}
\end{figure*}

\noindent\textbf{Reasoning with $r_{\mathrm{aux}}$.}
\label{appendix:case-raux}
\Cref{fig:qual-raux} compares two Qwen3.5-9B reward models trained on the same \textsc{Edit} pairs with the same recipe, except for the weight of $r_{\mathrm{aux}}$ ($\alpha{=}0.2$ versus $\alpha{=}0$).
The prompt asks for reddish-brown copper plating on a corroded lead strip.
Without $r_{\mathrm{aux}}$, the model takes the bright orange block in A for a thick copper layer and dismisses the patches in B as rust.
With $r_{\mathrm{aux}}$, the model describes the submerged portion of the strip in A as a bright orange mass and interprets the reddish-brown patches on the strip in B as copper plating. It therefore prefers B, in agreement with the human annotators.
This pair illustrates the intended effect of $r_{\mathrm{aux}}$, which rewards reasoning that identifies the property on which a pair differs.

\FloatBarrier
\section{Additional Implementation Details}
\label{appendix:impl}

\subsection{Preference Data Construction}
\label{sec:corpus}

\noindent\textbf{\textsc{Edit} corpus.}
The \textsc{Edit} corpus starts from $10{,}000$ HPDv3 training prompts, each yielding a pair with one to three planned edits (\Cref{tab:prompt-taxonomy}).
For each prompt, the reference image is drawn uniformly at random from its two HPDv3 images, independently of the human preference label.
\textsc{Verify} accepts an edit if it changes $0.8\%$--$35\%$ of the rendered pixels ($50\%$ or $60\%$ for two or three edits), confined to the edited elements, and if the edited region moves away from the reference image as the declared edit intends; failed edits are retried for up to three rounds, after which $1{,}519$ pairs are dropped.
A naturalized pair is retained only if its edit survives naturalization: we compute the correlation between the grayscale difference maps of the naturalized pair and of its renders, and compare it with a null distribution obtained by pairing each naturalized pair with the renders of a different pair; a pair is kept if its correlation exceeds the 95th percentile of this distribution.
This step removes $1{,}394$ pairs, leaving $7{,}087$ for training.

\begin{figure*}[p]
  \centering
  \includegraphics[width=\textwidth]{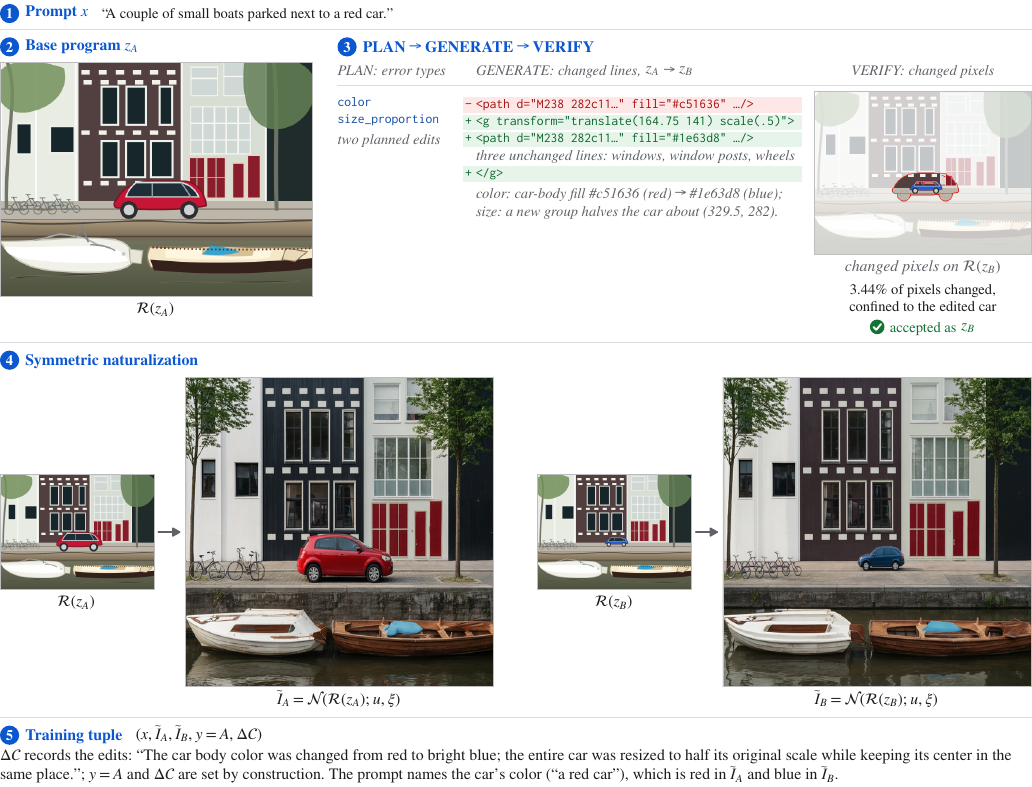}
  \caption{\textbf{The step-by-step construction of one \textsc{Edit} training pair.} (1)~An HPDv3 training prompt $x$. (2)~The base program $z_A$, written from $x$ and one HPDv3 image of this prompt used as the reference (\Cref{tab:prompt-plan-full}). (3)~In one editing call (\Cref{tab:prompt-decide-free}), the model plans two edits of the suggested types \texttt{color} and \texttt{size\_proportion} and applies them to $z_A$ (removed and added lines in red and green; gray italics summarize the rest): one changed line turns the car body from red to blue, and an added \texttt{scale(.5)} group halves the car. \textsc{Verify} marks the pixels that differ from $\mathcal{R}(z_A)$ (in color, outlined in red; unchanged pixels faded); the change covers $3.44\%$ of the pixels, within the bound for two edits, is confined to the car, and moves away from the reference image as declared, so it is accepted as $z_B$. (4)~Both renders are naturalized with the same instruction (\Cref{tab:prompt-naturalize}) and the same seed. (5)~The training tuple, with $\Delta\mathcal{C}$ as recorded.}
  \label{fig:dx-pipeline-edit}
\end{figure*}

\noindent\textbf{An \textsc{Edit} example.}
In \Cref{fig:dx-pipeline-edit}, each planned edit is a small code change, so its realization can be checked directly on the renders, and the recorded edit description becomes $\Delta\mathcal{C}$.
Since the prompt asks for a red car, the color edit makes $\tilde{I}_B$ violate it, and the difference survives naturalization with a shared instruction and seed.

\noindent\textbf{\textsc{Resample} corpus.}
The \textsc{Resample} corpus is built from the same $10{,}000$ prompts.
For each prompt, \textsc{Plan} writes 5 to 12 constraints ($9.34$ on average) from the given text prompt alone (\Cref{tab:prompt-rs-assert}), each as an assertion in the predicate language of \Cref{tab:pred-lang}, and \textsc{Generate} draws four programs independently (\Cref{tab:prompt-rs-draw}).
Since no program exists when the constraints are written, they refer to scene roles such as \texttt{@river} rather than to element ids.
In each program, every role is bound to its instances, each given by the ids of the elements that draw it; a role is bound by name when an id matches it and otherwise by a model call that sees the program (\Cref{tab:prompt-rs-bind}).
\textsc{Verify} executes the constraints on each program and takes a program that satisfies the most as the chosen one and a program that satisfies the fewest as the rejected one, breaking ties at random.
Prompts whose four programs all satisfy the same number of constraints are discarded, which removes $2{,}069$ prompts.
A VLM judge (GPT-5.6-sol) then compares the two renders in both presentation orders, each with a confidence from 0 to 3, and discards the pair only if both orders prefer the rejected render with confidence 3; this removes $1{,}080$ pairs, leaving $6{,}851$ for the final training dataset.

\begin{figure*}[p]
  \centering
  \includegraphics[width=\textwidth]{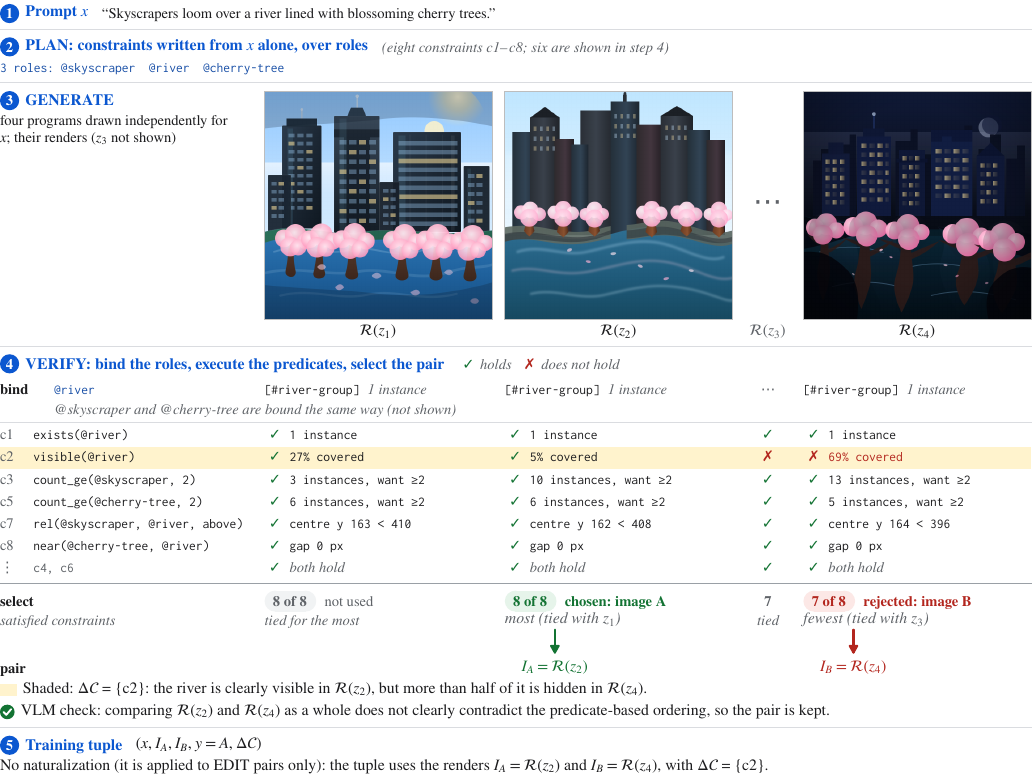}
  \caption{\textbf{The construction of one \textsc{Resample} pair, step by step.} (1)~An HPDv3 training prompt $x$.
  (2)~\textsc{Plan} writes constraints over scene roles from the given $x$ (\Cref{tab:prompt-rs-assert}), in the predicate
  language of \Cref{tab:pred-lang}. (3)~\textsc{Generate} draws four programs for $x$ independently
  (\Cref{tab:prompt-rs-draw}).
  (4)~\textsc{Verify} binds each role in each program to a list of instances, by name or with \Cref{tab:prompt-rs-bind}, executes the constraints, and pairs a program that satisfies the most constraints with one that satisfies the fewest, chosen at random among ties, here $z_2$ and $z_4$.
  Of the eight constraints, only $c_2$ differs: opaque elements cover $5\%$ of the river's bounding box in $z_2$ and $69\%$ in $z_4$, above the $50\%$ that \texttt{visible} allows. The pair also passes the VLM check.
  (5)~\textsc{Resample} pairs are not naturalized, so the
  training tuple uses the two renders.}
  \label{fig:dx-pipeline-b}
\end{figure*}

\noindent\textbf{A \textsc{Resample} example.}
In \Cref{fig:dx-pipeline-b}, \textsc{Plan} writes eight constraints over three roles, shown in the compact form \texttt{pred(args)}.
Programs $z_1$ and $z_2$ satisfy all eight and $z_3$ and $z_4$ seven; the random tie-break selects $(z_2, z_4)$.
The two differ only on \texttt{visible(@river)}: $69\%$ of the river's box is covered in $z_4$, more than the default tolerance of $50\%$, so $\Delta\mathcal{C}=\{c_2\}$.

\subsection{Preference Evaluation}

\noindent\textbf{Benchmarks.}
We build GenAI-Pairs$^*$ from the human ratings released with the compositional benchmark of \citet{li2024genai}, in which each prompt has images from six generators and each image carries three $1$--$5$ ratings of its alignment with the prompt.
For each prompt, we pair images from different generators if the two images’ mean alignment ratings differ by at least one point. We treat the higher-rated image as preferred.
We keep at most three pairs per prompt, choosing the largest gaps first, and sample $2{,}000$ of the resulting pairs uniformly at random.
For HPDv3, we use $1{,}000$ pairs of its $14{,}400$-pair test split, balanced across the $36$ combinations of image sources (eight generators and real photographs) that produced the two images.

\noindent\textbf{Baseline implementation.}
The reward models trained on HPDv3 follow our recipe, with HPDv3 training pairs in place of our constructed pairs and the verdict reward only. For AutoRubric-T2I~\cite{kao2026autorubric} and ARR~\cite{tian2026auto}, we run the official code to derive rubrics from HPDv3 training pairs, and the untuned backbone of the corresponding size applies them as in that code.
For UnifiedReward~\cite{wang2025unified}, we use the released checkpoints of the corresponding model backbone with their official pairwise judgment prompt, and parse the verdict from their own output format.

\noindent\textbf{Evaluation protocol.}
Open-source generative reward models are decoded once in each presentation order with temperature $0.6$, top-$p$ $0.95$, and at most $4096$ generated tokens.
For all generative reward models, the verdict is parsed from the final answer, and accuracy is the fraction of correct verdicts among all responses, averaged over both orders.

\subsection{Text-to-Image RL}

\noindent\textbf{Experimental settings.}
We start from the Flow-GRPO implementation on the verl-omni framework and fine-tune SD3.5-Medium with a LoRA adapter of rank $32$ and alpha $64$ on the attention projections, the AdamW optimizer ($\beta_1=0.9$, $\beta_2=0.999$, weight decay $1\times10^{-4}$) at a learning rate of $1\times10^{-4}$, and no KL regularization.
Each step samples $8$ prompts and generates $8$ images per prompt at $512\times512$ with $10$ denoising steps and an SDE noise level of $0.8$; the PPO mini-batch size is $4$.
Within each group of $8$ images, the reward model judges all $8\times7=56$ ordered pairs, i.e., both presentation orders of every pair, and each image's win rate over these comparisons is used as its reward.
The reward model decodes with temperature $0.6$, top-$p$ $0.95$, and at most $4096$ generated tokens.
For evaluation, all generators sample at $512\times512$ with a classifier-free guidance scale of $4.5$ for 28 steps.

\noindent\textbf{Benchmarks.}
GenEval uses $553$ prompts, with four images generated per prompt and scored by the official detection-based evaluator.
UniGenBench++ uses $600$ short and $600$ long prompts with four images each, judged by the released evaluator (UniGenBench-EvalModel-qwen3vl-32b-v1) at temperature $0$.
GenEval~2 uses its $800$ prompts with one image each and reports Soft-TIFA in its arithmetic-mean (AM) and geometric-mean (GM) forms, scored by Qwen3-VL-8B-Instruct as in the official code.
T2I-CompBench uses $300$ prompts in each of the eight categories of its extended version T2I-CompBench++ (color, shape, texture, 2D and 3D spatial relations, non-spatial relations, numeracy, and complex prompts), with ten images per prompt scored by the official evaluator of each category; its avg.\ column is the unweighted mean of the eight category scores.

\FloatBarrier
\section{Prompts}
\label{appendix:prompts}

This section reproduces the main prompts used to construct the preference pairs and to train the reward models.

\noindent\textbf{Controlled edit (\textsc{Edit}).}
The base program $z_A$ is written from the text prompt and the reference image (\Cref{tab:prompt-plan-full}).
The editing prompt (\Cref{tab:prompt-decide-free}) receives the text prompt, $z_A$, and suggested error types from the taxonomy of \Cref{tab:prompt-taxonomy}; the model first plans one to three edits and then applies them to obtain $z_B$.
\textsc{Verify} for \textsc{Edit} is rule-based and uses no prompt.
Both images of a pair are naturalized with the same instruction (\Cref{tab:prompt-naturalize}).

\promptbox{prompts/plan_svg_full.txt}{%
\textbf{Writing the initial program.} The model receives the text prompt (\texttt{\{prompt\}}) and the reference image (\texttt{\{ref\_image\}}) and writes the base program $z_A$.}{tab:prompt-plan-full}

\promptbox{prompts/inject_taxonomy.txt}{%
\textbf{The error-type taxonomy.} The closed set of seven error types that the editing step may use.}{tab:prompt-taxonomy}

\promptbox{prompts/inject_decide_free_v2.txt}{%
\textbf{Planning and applying edits.} The model first plans the edits, declaring their types and descriptions, and then applies them to the SVG. \texttt{\{feedback\}} is empty in the first round and, after a rejection, states the reason given by \textsc{Verify}: no SVG, a render failure, too few or too many changed pixels, or a failed region check.}{tab:prompt-decide-free}

\promptbox{prompts/naturalize.txt}{%
\textbf{Symmetric naturalization.}
We use the same image-editing model, instruction, output resolution, and random seed for both candidates.
}{tab:prompt-naturalize}

\noindent
\textbf{Independent resampling (\textsc{Resample}).}
The assertions are written from the text prompt alone (\Cref{tab:prompt-rs-assert}), in the predicate language of
\Cref{tab:pred-lang}, which fills its \texttt{\{spec\}} slot.
Programs are drawn for the prompt independently (\Cref{tab:prompt-rs-draw}).
In each program, the roles named in the assertions are bound to their instances, by name when an \texttt{id} matches the
role and otherwise by a model call (\Cref{tab:prompt-rs-bind}).
\textsc{Verify} then executes the assertions in code and applies the VLM check described in \Cref{sec:corpus}.

\promptbox{prompts/predicates_v2.txt}{%
\textbf{The predicate language.} The predicates and selector syntax an assertion may use; it also specifies the executor that evaluates the assertions on a program. A role is evaluated per instance (one object, possibly drawn with several elements): counts are over instances, and an instance's box is the union of its elements' boxes.}{tab:pred-lang}

\promptbox{prompts/rs_assert_v2.txt}{%
\textbf{Writing assertions from a prompt.} The model sees only the text prompt. Selectors are role names, bound to each
program's own \texttt{id}s afterwards.}{tab:prompt-rs-assert}

\promptbox{prompts/rs_draw.txt}{%
\textbf{Drawing a program for a prompt.} Each program is drawn independently from the text prompt, with a
descriptive \texttt{id} on every element a reader might refer to.}{tab:prompt-rs-draw}

\promptbox{prompts/rs_bind_v2.txt}{%
\textbf{Binding roles to \texttt{id}s.} Asked once per program for the roles not matched by name. An answer is kept only
if it selects an element of that program; \texttt{null} records a missing object.}{tab:prompt-rs-bind}

\noindent\textbf{Reward-model training.}
\Cref{tab:prompt-grader} gives the prompt of our generative pairwise reward model, and \Cref{tab:prompt-thinkaux} gives the prompt of the LLM scorer $\mathcal{S}$ of the auxiliary reasoning reward $r_{\mathrm{aux}}$ (\Cref{section:method-training}).
The scorer sees text only: the text prompt, which image carries the recorded difference $\Delta\mathcal{C}$, a description of $\Delta\mathcal{C}$, and the reasoning of the sampled response.
Its verdict is the last \texttt{full}, \texttt{partial}, or \texttt{none} in its reply; only \texttt{full} counts as \texttt{correct}, giving $r_{\mathrm{aux}}=1$.

\promptbox{prompts/grader.txt}{%
\textbf{Reward model prompt.}}{tab:prompt-grader}

\promptbox{prompts/thinkaux_judge.txt}{%
\textbf{Prompt of the LLM scorer of $r_{\mathrm{aux}}$.} Its slots take the text prompt (\texttt{\{caption\}}), the image
that carries $\Delta\mathcal{C}$ (\texttt{\{worse\_label\}}), the description of $\Delta\mathcal{C}$
(\texttt{\{error\_description\}}) and the reasoning of the sampled response (\texttt{\{trace\}}).}{tab:prompt-thinkaux}

\end{document}